\documentclass[10pt,twocolumn,letterpaper]{article}
\usepackage[T1]{fontenc}
\usepackage[pagenumbers]{cvpr}
\usepackage{tabularx,array,makecell,multirow,placeins}
\definecolor{cvprblue}{rgb}{0.21,0.49,0.74}
\usepackage[pagebackref,breaklinks,colorlinks,allcolors=cvprblue]{hyperref}
\def\confName{CVPR}
\def\confYear{2027}
\title{Scorpis: Building an Embodied Vision--Language Model through Supervision and Capability Integration}
\author{\parbox{0.96\textwidth}{\centering
{\normalsize \mbox{Tan Su\textsuperscript{*}},\hspace{0.45em} \mbox{HaoXiang Yang\textsuperscript{*}},\hspace{0.45em} \mbox{Binghui Xie\textsuperscript{*\textdaggerdbl{}}},\hspace{0.45em} \mbox{Yangkai Wei\textsuperscript{*\textdagger{}}},\hspace{0.45em} \mbox{Ruxin Wang},\hspace{0.45em} \mbox{Bingjie WANG},\hspace{0.45em} \mbox{Xinyi Li},\\[1pt]
\mbox{Jinghao Li},\hspace{0.45em} \mbox{Peiran Dong},\hspace{0.45em} \mbox{Tianyi Zhang},\hspace{0.45em} \mbox{Zexi Li},\hspace{0.45em} \mbox{Ruize Gao},\hspace{0.45em} \mbox{Weilin Ruan},\hspace{0.45em} \mbox{Yingjie Xu},\hspace{0.45em} \mbox{Han Yang},\\[1pt]
\mbox{Shiyuan Deng},\hspace{0.45em} \mbox{Haojian Huang},\hspace{0.45em} \mbox{Jianghan Wang},\hspace{0.45em} \mbox{Hongli Shen},\hspace{0.45em} \mbox{Kaiwen Zhou},\hspace{0.45em} \mbox{James Cheng},\hspace{0.45em} \mbox{Yinchuan Li}\endgraf}
\vspace{3pt}
{\footnotesize \mbox{\textsuperscript{*}~These authors contributed equally.}\quad \mbox{\textsuperscript{\textdagger{}}~Project lead.}\quad \mbox{\textsuperscript{\textdaggerdbl{}}~Corresponding author.}\endgraf}}}
\hypersetup{pdfauthor={Tan Su, HaoXiang Yang, Binghui Xie, Yangkai Wei, Ruxin Wang, Bingjie WANG, Xinyi Li, Jinghao Li, Peiran Dong, Tianyi Zhang, Zexi Li, Ruize Gao, Weilin Ruan, Yingjie Xu, Han Yang, Shiyuan Deng, Haojian Huang, Jianghan Wang, Hongli Shen, Kaiwen Zhou, James Cheng, Yinchuan Li}}
\usepackage{latexml}
\newcommand{\ScorpisOverviewCaption}{\textbf{Overview of Scorpis, our embodied vision-language model.} Scorpis integrates four core capabilities: visual understanding, spatial grounding, embodied reasoning, and task planning. On the input side, it processes language instructions together with single images, ordered image sequences, or videos. On the output side, it produces natural-language answers, option selections, and explicit two-dimensional point coordinates, supporting perception, reasoning, and planning through a unified vision-language interface.}
\iflatexml\else
\AddToHook{cmd/@maketitle/after}{%
\par\noindent\begin{minipage}{\textwidth}\centering
\includegraphics[width=\linewidth]{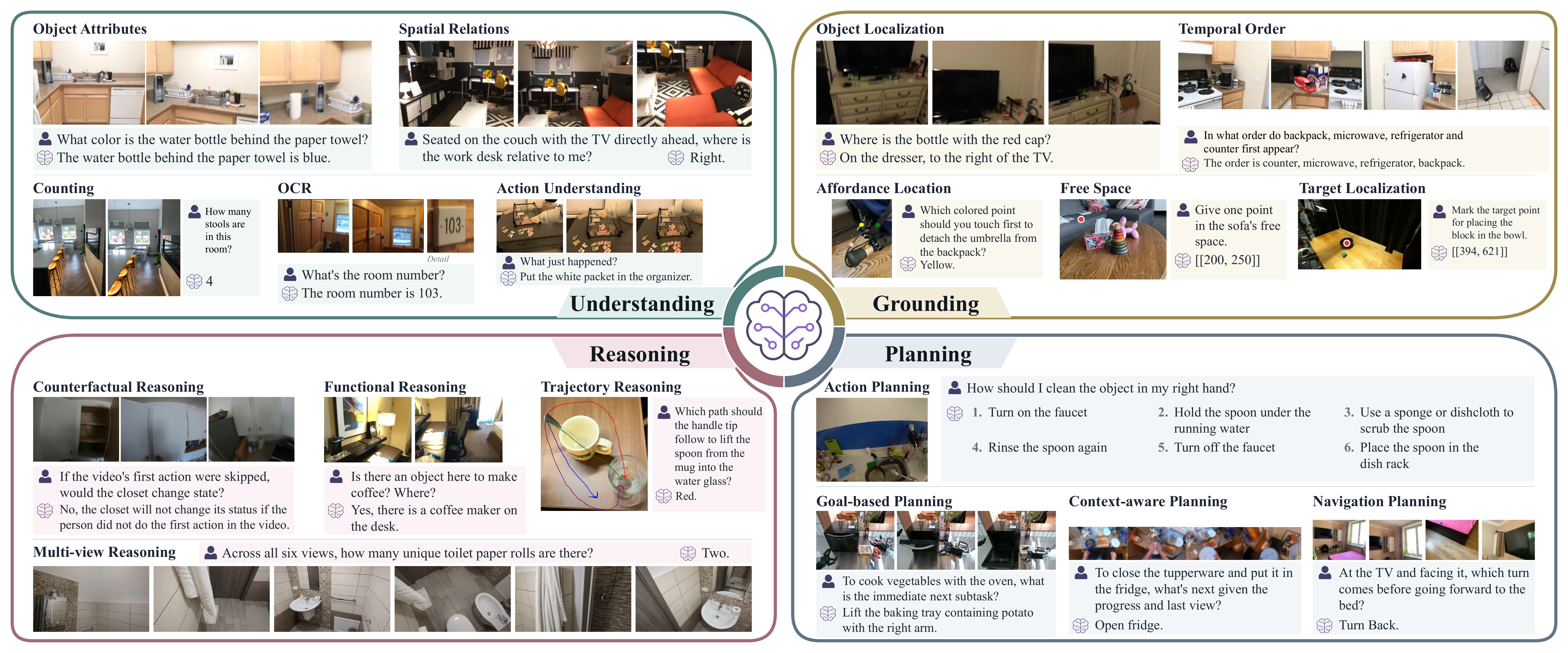}
\captionof{figure}{\ScorpisOverviewCaption}\label{fig:overview}
\end{minipage}\par\medskip
}
\fi
\begin{document}
\maketitle
\iflatexml
\begin{figure}
\centering
\includegraphics[width=\linewidth]{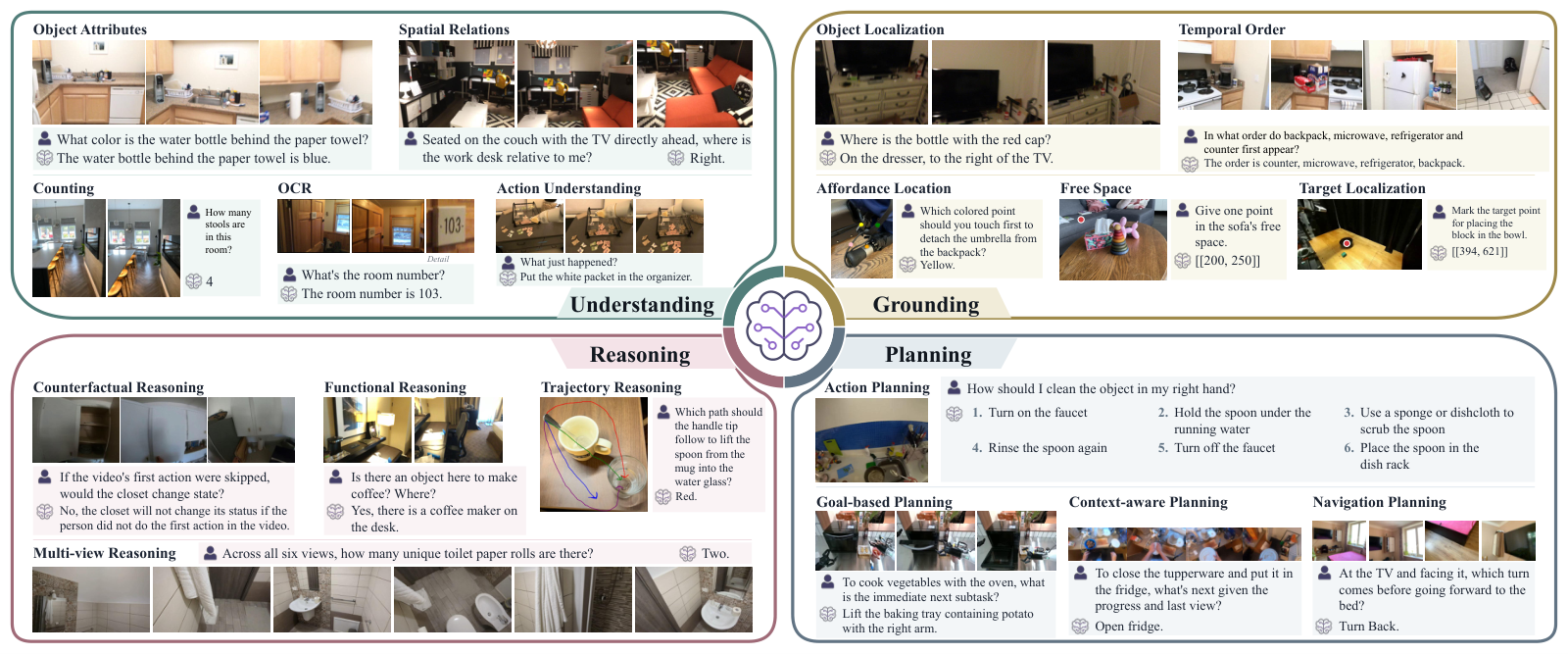}
\caption{\ScorpisOverviewCaption}\label{fig:overview}
\end{figure}
\fi
\begin{abstract}
Embodied vision-language models require a reusable combination of scene question answering, visual reasoning, and spatial grounding. We introduce Scorpis, an embodied vision-language model built on Qwen3-VL-8B-Instruct, together with its training and evaluation recipe. The model first receives approximately 1.05 million examples of multisource embodied supervision, followed by reasoning adaptation on 10,000 multiple-choice examples spanning eight capability families. Starting from this reasoning model, we perform domain-routed representation distillation on responses sampled from the current student. The original backbone teacher supervises mixed embodied prompts, while an expert in scene question answering supervises scene prompts, with equal loss weights across domains. Scorpis achieves Avg Scores of 60.89 and 66.42 in Embodied-Arena's capability and benchmark views, respectively, the highest among the compared models. Empirical studies of data composition, parameter merging, and teacher distillation show that increasing historical replay does not yield monotonic gains, merging implementations change cross-task performance, and further multi-teacher training can improve individual tasks while the aggregate first rises and then falls. Together, these results reveal trade-offs between specialization and cross-task capability retention in a single embodied model. We provide training recipes, task-level evaluations, and empirical findings on capability integration, and plan to release model weights to support further research.

\end{abstract}
\section{Introduction}\label{sec:intro}

Advances in image and video understanding and instruction following have made general-purpose vision-language models (VLMs) an important foundation for embodied intelligence. Recent embodied foundation models extend these capabilities through multitask training to embodied question answering, reasoning, and spatial grounding. As models take on increasingly diverse tasks, a central challenge is to develop these capabilities within a single model while sustaining performance across tasks during further specialization.~\cite{bai2025qwen3,dang2026rynnbrainopenembodiedfoundation,li2017learning}

This challenge spans the construction of an embodied model. Large-scale, multisource supervision establishes a broad task foundation, while targeted data and training can improve particular capabilities. Yet learning objectives differ across tasks, and specialized adaptation can improve one task while reducing performance on others. We argue that an embodied model with broad practical value should pursue embodied question answering, reasoning, and spatial grounding as joint capability objectives, incorporating both specialization and integration into its training design. Guided by this view, this paper studies the construction of an embodied model through large-scale embodied supervision, choice-based reasoning adaptation, and multi-teacher representation distillation, and examines the gains and trade-offs of different construction choices through cross-task experiments.

We introduce Scorpis, an 8.77B-parameter embodied VLM built on Qwen3-VL-8B-Instruct that supports embodied question answering, reasoning, and two-dimensional spatial grounding from image and video inputs. Figure~\ref{fig:overview} illustrates this capability scope through examples of understanding, grounding, reasoning, and planning: identifying scene content and activities, locating task-relevant objects and regions, reasoning from physical and multi-view evidence, and answering questions about action or navigation steps. The model integrates specialized capabilities through tailored supervised fine-tuning (SFT) and multi-teacher post-training. It achieves Avg Scores of 60.89 and 66.42 in Embodied-Arena's capability and benchmark views, respectively, leading both comparisons. These results demonstrate the aggregate performance of Scorpis across diverse embodied tasks.~\cite{bai2025qwen3}

\begin{figure*}[tbp]
\centering
\iflatexml\includegraphics[width=\linewidth]{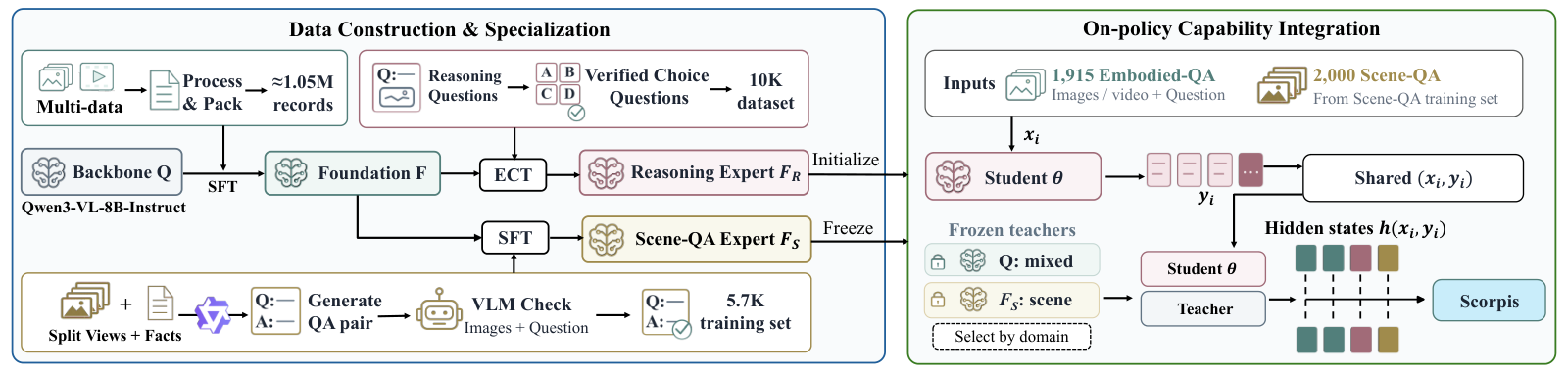}\else\includegraphics[width=\linewidth]{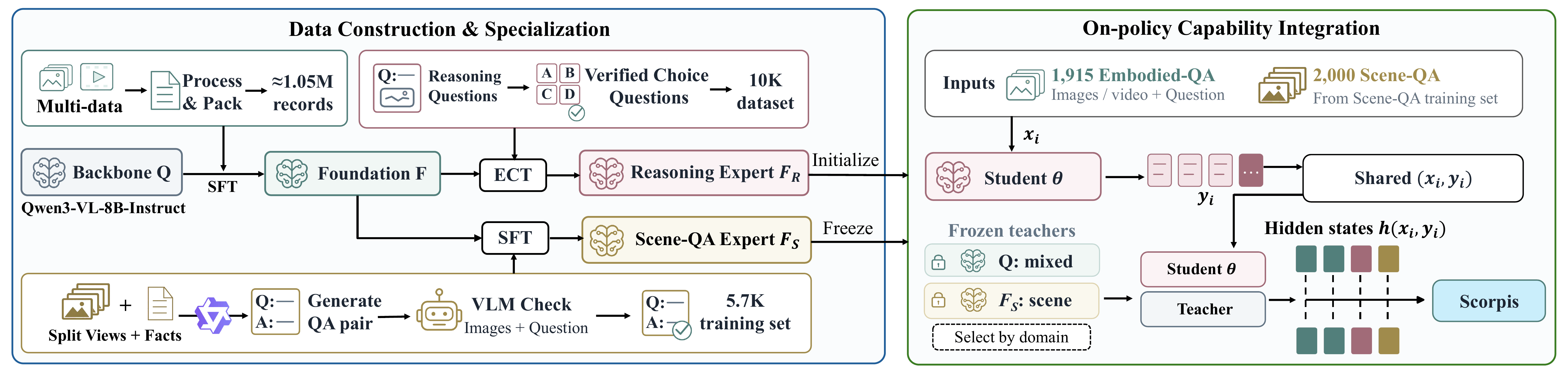}\fi
\caption{\textbf{Training pipeline of Scorpis.} Left: Multisource supervised fine-tuning adapts backbone Q into an embodied foundation $F$. From $F$, choice-based reasoning supervision and supervised training on visually verified scene question-answer pairs produce experts $F_{\mathrm{R}}$ and $F_{\mathrm{S}}$, respectively. Right: MOPRD initializes the student from $F_{\mathrm{R}}$, with frozen teachers Q and $F_{\mathrm{S}}$ supervising mixed embodied and scene prompts, respectively. The student first generates a response; the student and its assigned teacher then process the same input-response sequence. Matching hidden states at response positions updates the student, which performs inference independently after training.}
\label{fig:training_graph}
\end{figure*}

Figure~\ref{fig:training_graph} summarizes the construction of Scorpis, connecting large-scale embodied supervision, specialized adaptation, and teacher integration. Approximately 1.05 million multisource embodied examples first establish a shared foundation for question answering, reasoning, and spatial grounding. We then apply Embodied Choice Tuning (ECT), which presents visual observations and questions together with confusable answer choices and uses the correct option letter as the supervision target to train the model to make visually grounded judgments. In parallel, we train an expert in scene question answering from the same foundation model to produce visually grounded answers. Finally, multi-teacher on-policy representation distillation (MOPRD) uses the reasoning-adapted model as the student, with the scene expert supervising scene questions and the original backbone teacher supervising mixed embodied questions. Representation supervision from these teachers is applied to responses generated by the student itself. The resulting student performs inference independently.~\cite{yang2026oprd,ma2026mopd}

We further study capability integration at three levels: data composition, parameter merging, and teacher distillation. Data experiments compare joint training with different replay proportions; parameter experiments examine merging endpoints, coefficients, and implementations; teacher experiments track task-level changes during multi-teacher training. Within the tested recipes, increasing historical replay does not yield monotonic gains, merging implementations alter performance across tasks, and extending multi-teacher training can continue to improve individual tasks while reducing the overall mean. These findings characterize the trade-offs between specialization and aggregate performance, informing the organization of training data, model combination, and training duration.

Our main contributions are as follows.

\begin{itemize}
\item Scorpis, an embodied vision-language model. We build an 8.77B-parameter VLM that supports embodied question answering, reasoning, and spatial grounding within a single model, and demonstrate its combined capabilities through nine benchmarks and model comparisons. We plan to release model weights to support further research and applications.
\item A complete construction recipe. We connect million-scale multisource supervision, ECT-based reasoning adaptation, and domain-routed multi-teacher representation distillation, specifying the roles of student initialization, the scene teacher, and the original backbone teacher, together with stage-specific data organization and training configurations.
\item An empirical study of capability integration. Across data-, parameter-, and teacher-based integration, we analyze cross-task trade-offs in replay, merging, and continued distillation by considering specialized gains, performance on other tasks, and training conditions, providing empirical guidance for further adaptation of embodied models.
\end{itemize}
\section{Related Work and Methodological Foundations}\label{sec:related}

\subsection{Embodied Vision-Language Models and Capability Evaluation}

Recent embodied vision-language models pursue capability enhancement through broader data coverage, reasoning-oriented training, and coordination across tasks. RoboBrain 2.0~\cite{team2025robobrain} uses progressive training to move from general spatiotemporal understanding to embodied tasks and reasoning, while RynnBrain~\cite{dang2026rynnbrainopenembodiedfoundation} combines large-scale embodied supervision with spatiotemporal grounding to support perception, reasoning, and planning. For reasoning-oriented training, Cosmos-Reason1~\cite{azzolini2025cosmos} combines physical common-sense supervision with reinforcement learning, and SpaceR~\cite{ouyang2025spacer} strengthens video spatial reasoning through object-map generation and associated spatial rewards. To coordinate multiple tasks, Embodied-R1.5~\cite{yuan2026embodied} combines automated data construction with multi-task balanced reinforcement learning, while ABot-ER~\cite{ding2026abot} uses data-model co-evolution and task-conditioned low-rank updates. We pursue this goal by combining multi-source embodied supervision, choice-based reasoning adaptation, and teacher distillation to build Scorpis for embodied question answering, reasoning, and spatial grounding.

Evaluating these models requires assessing performance across diverse embodied tasks. Embodied-Arena~\cite{ni2025embodied} brings together benchmarks for scene question answering (OpenEQA~\cite{majumdar2024openeqa}), embodied reasoning (ERQA~\cite{team2025gemini}), video spatial understanding (VSIBench~\cite{yang2025thinking}), and language-conditioned placement (Where2Place~\cite{yuan2024robopoint}), providing complementary benchmark and capability views for evaluating Scorpis.

\subsection{Visual Instruction Supervision and Choice-Based Adaptation}

Visual instruction tuning uses different generation targets to train models to understand images and answer questions. LLaVA~\cite{liu2023visual} uses conversations, detailed descriptions, and complex reasoning responses as natural-language supervision. Multimodal-CoT~\cite{zhang2023multimodal} separates rationale generation and answer inference into two supervised stages, using explicit reasoning to support answer prediction. Focusing on the roles of candidate information and output targets, Embodied Choice Tuning (ECT) combines confusable alternatives with supervision on the correct option letter to study whether compact decision targets improve transfer across embodied capabilities. We adopt this supervision design for embodied reasoning adaptation and further investigate how the resulting capabilities can be integrated with scene question answering and spatial grounding.

\subsection{Data Replay and Parameter Merging}

Data replay reuses training examples, while parameter merging combines fine-tuned model weights.~\cite{wortsman2022model} In continual instruction tuning, InsCL~\cite{wang2024inscl} selects historical examples using task similarity and instruction information to mitigate forgetting during adaptation. At the parameter level, Task Arithmetic~\cite{ilharco2022editing} constructs task vectors from weight differences before and after fine-tuning, then combines task capabilities through vector operations. TIES-Merging~\cite{yadav2023ties} reduces interference by trimming small updates and resolving sign conflicts, while DARE~\cite{yu2024language} randomly drops and rescales task updates to support subsequent parameter merging. We investigate joint training, replay, and parameter merging as different routes to capability integration, examining how specialized learning for embodied reasoning and scene question answering can be combined and how this affects other embodied tasks.

\subsection{Knowledge Distillation and Multi-Teacher Capability Integration}

Knowledge distillation guides student learning through teacher predictions or representations. Hinton et al.~\cite{hinton2015distilling} use temperature-softened output probabilities as targets, while FitNets~\cite{romero2014441} additionally supervises intermediate student representations with teacher features. For autoregressive language models, Generalized Knowledge Distillation (GKD)~\cite{agarwal2024policy} matches teacher and student output distributions on student-generated sequences, providing supervision on response prefixes actually visited by the student. Multi-domain post-training further faces the problem of preserving the strengths of domain specialists while integrating them into a single model. Multi-Teacher On-Policy Distillation (MOPD)~\cite{ma2026mopd} addresses this problem by separating independent specialist training from student capability integration and using the corresponding domain teacher's output distribution as supervision on student-generated responses. At the level of supervision signals, On-Policy Representation Distillation (OPRD)~\cite{yang2026oprd} provides internal supervision through hidden-state matching. We adopt a multi-teacher on-policy representation distillation (MOPRD) configuration based on these existing methods, applying domain-specific teacher guidance and representation matching to embodied post-training and evaluating its role in integrating reasoning, scene question answering, and spatial grounding.
\section{Model Construction}\label{sec:construction}

\subsection{Model Overview and Training Pipeline}

Scorpis is an 8.77B-parameter embodied vision--language model built on Qwen3-VL-8B-Instruct to support embodied question answering, visual reasoning, and two-dimensional spatial grounding. As illustrated in Figure~\ref{fig:overview}, a shared interface accepts language instructions with single images, ordered images, or sampled video frames and produces natural-language answers, option selections, or two-dimensional coordinates.~\cite{bai2025qwen3}

Figure~\ref{fig:training_graph} summarizes the construction pipeline for Scorpis. Multisource embodied supervision first adapts the backbone $Q$ into a shared foundation $F$. One branch trains a reasoning expert $F_{\mathrm{R}}$ with choice-based supervision. The other trains an expert in scene question answering, $F_{\mathrm{S}}$, using visually verified question-answer pairs with multiple observations per scene. MOPRD initializes its student from $F_{\mathrm{R}}$ and uses frozen teachers $Q$ and $F_{\mathrm{S}}$ to supervise mixed embodied and scene inputs, respectively. The resulting student integrates these capabilities for standalone inference.~\cite{ma2026mopd,yang2026oprd}

\subsection{Multisource Embodied Supervised Fine-Tuning}

We train the shared embodied foundation on approximately 1.05 million records spanning general multimodal understanding, spatial relations and grounding, and action, temporal, and task-related question answering. General tasks include image question answering, text recognition, document understanding, and chart understanding. Task-appropriate answer supervision exposes the model to diverse observations and output requirements before specialized adaptation, providing a common initialization for both experts. Input composition, record counts, and preprocessing details are provided in Appendix~\ref{sec:construction_data}.

\subsection{Training the Embodied Reasoning Expert}

Starting from the embodied foundation model, we train a reasoning expert through Embodied Choice Tuning (ECT) to strengthen judgments grounded in visual observations and question conditions. Choice-based supervision presents related but confusable judgments together, with the correct option identifying the judgment consistent with the given evidence and conditions.

We construct an embodied multiple-choice training set of 10,000 examples spanning eight capability groups: action, state, task, spatial, multi-view, pointing, trajectory, and other visual reasoning. Each example contains visual observations, a question, and four candidate answers. Detailed data construction and filtering procedures are provided in Appendix~\ref{sec:construction_data}.

The target consists of the correct option letter followed by the end-of-sequence marker. We use standard autoregressive cross-entropy, computing the loss only at valid answer positions. Let $x_i$ denote the multimodal input including the candidates, $z_i$ the target answer sequence, and $T_i$ its supervised length. The training objective is:

\begin{equation}
\mathcal{L}_{\mathrm{SFT}} = -\frac{\sum_i\sum_{t=1}^{T_i}
\log p_\theta(z_{i,t}\mid x_i,z_{i,<t})}{\sum_i T_i}.
\label{eq:supervised_loss}
\end{equation}

The resulting embodied reasoning expert initializes the student in the subsequent MOPRD stage.

\subsection{Training the Scene Expert}

We independently train the scene expert from the embodied foundation model. Training emphasizes locating question-relevant objects, states, and spatial cues across multiple observations of a scene and combining evidence from different views into open-ended answers.

We construct scene question answering data with multiple observations per scene, covering seven capabilities: object localization, object recognition, state recognition, attribute recognition, spatial understanding, functional reasoning, and environmental common sense. The dataset contains 5,700 training and 300 validation examples, split by scene group. The lower-left branch in Figure~\ref{fig:training_graph} summarizes question-answer generation from multiple observations and scene facts, followed by visual verification. Detailed data sources, construction, and filtering procedures are provided in Appendix~\ref{sec:construction_data}.

Training targets consist of natural-language answers followed by the end-of-sequence marker. We use the autoregressive cross-entropy loss in Section~3.3, computed only at valid answer positions. The resulting scene expert serves as a frozen teacher in the subsequent MOPRD stage, providing representation supervision for scene questions.

\subsection{Capability Integration via MOPRD}

Following specialized adaptation, we perform capability integration through multi-teacher on-policy representation distillation (MOPRD). This training recipe combines domain-routed multi-teacher integration from MOPD with representation supervision from OPRD. We initialize the student from the embodied reasoning expert and assign teachers according to the category of each training input: the original backbone provides representation supervision for mixed embodied questions, while the scene expert provides supervision for scene questions. Teacher assignment follows predefined data-domain labels, with each input supervised by its corresponding teacher.~\cite{ma2026mopd,yang2026oprd}

The shared input-response sequence in Figure~\ref{fig:training_graph} (right) links student generation to teacher representation supervision. For each multimodal input, the student first generates a response using its current policy. The student and the teacher selected by data domain then process the same input and student response, extracting corresponding hidden representations at valid response positions. The frozen teacher's representations provide training targets along this student-generated sequence.

We directly compute the mean squared error between corresponding student and teacher hidden representations. Within each domain, the loss is averaged over valid response positions, layers, and hidden dimensions, and the resulting domain means are combined through weighted aggregation. Let $x_i$ denote a multimodal input and $y_i$ a student-generated response. The training objective is:

\begin{equation}
\boxed{\begin{aligned}
\mathcal{L}_{\mathrm{MOPRD}}
={}&\sum_{d\in\mathcal{D}_B}
\frac{w_d}{\sum_{c\in\mathcal{D}_B}w_c}\frac{1}{N_dLH}\\
&\cdot\sum_{i:d_i=d}\sum_t m_{it}\sum_{\ell=1}^{L}
\Big\|h^\ell_{\theta}(x_i,y_i)_t\\[-1pt]
&\hspace{64pt}-\operatorname{sg}\!\left[h^\ell_{\phi_d}(x_i,y_i)_t\right]\Big\|_2^2.
\end{aligned}}
\label{eq:moprd_loss}
\end{equation}
\[
N_d=\sum_{i:d_i=d}\sum_t m_{it},\qquad
\mathcal{D}_B=\{d\mid N_d>0\}.
\]

Here, $i$ indexes student-generated responses, $d_i$ denotes the corresponding data domain, and $m_{it}$ indicates valid response positions. $h_\theta^\ell$ and $h_{\phi_d}^\ell$ are the hidden representations of the student and the teacher assigned to domain $d$, respectively. $L$ and $H$ denote the number of supervised layers and the hidden dimension. $N_d$ counts valid response positions for domain $d$ across the complete batch contributing to one parameter update, and $\operatorname{sg}$ denotes stop-gradient. The two domains receive equal base weights, which are renormalized over the domains present in the batch.

Throughout training, teacher parameters remain frozen and sampled responses are treated as fixed sequences for representation computation. Gradients update only the student model, which performs inference independently after training. Training configurations are provided in Appendix~\ref{sec:construction_data}, while capability-integration results and comparisons between training schemes are presented in Section~\ref{sec:analysis}.

\subsection{Training Configurations and Model Export}

We apply low-rank adaptation (LoRA)~\cite{hu2021lora} to the language model at all stages. Learning rates are $10^{-4}$ for foundation training and $10^{-5}$ for expert adaptation and MOPRD. MOPRD updates the reasoning expert's adapters using 3,915 prompts: 1,915 mixed embodied questions and 2,000 scene questions drawn from the scene expert's training set. We use the model after 80 rollout iterations and merge its adapters into the backbone for standalone inference. Complete training configurations, batch organization, and export settings are provided in Appendix~\ref{sec:construction_data}.
\section{Evaluation Setup}\label{sec:protocol}

\subsection{Embodied-Arena and Evaluation Rationale}

Our evaluation examines how embodied question answering, reasoning, and spatial grounding coexist in a single model. This requires tasks with different observation formats, task conditions, and response requirements, together with measures of both aggregate performance and individual capabilities. We evaluate Scorpis on Embodied-Arena, whose task coverage aligns with these goals.~\cite{ni2025embodied}

Embodied-Arena organizes 25 fine-grained dimensions under seven core capabilities: object perception, spatial perception, temporal perception, embodied knowledge, embodied reasoning, embodied navigation, and embodied task planning.~\cite{ni2025embodied}

\subsection{Evaluation Tasks and Capability Coverage}

We use the 2D embodied question-answering evaluation within the Embodied-Arena question-answering track, covering nine benchmarks: RoboVQA, VSIBench, OpenEQA, Where2Place, ERQA, UniEQA, EmbSpatial, Cosmos, and VABench-Point. Tasks provide single images, multiple images, or video observations and require open-ended answers, candidate selection, numerical predictions, or two-dimensional positions. These varied input and output requirements test the model's ability to address multiple embodied tasks through a shared vision-language interface.

The nine benchmarks provide complementary coverage of our target capabilities. OpenEQA and RoboVQA assess questions about environments, activity sequences, and task states. ERQA tests judgments grounded in visual observations and task conditions. VSIBench tests video spatial understanding, and EmbSpatial tests egocentric spatial relations in images. Where2Place and VABench-Point require language conditions to be grounded in specific image locations. UniEQA and Cosmos extend coverage across additional embodied question types. The appendix details each benchmark's evaluation objective, observation format, response requirements, and scoring method.~\cite{ni2025embodied,majumdar2024openeqa,team2025gemini,yang2025thinking,yuan2024robopoint,sermanet2024robovqa,du2024embspatial}

\subsection{Evaluation Views and Result Reporting}

Embodied-Arena reports results in two views: the benchmark view presents performance by dataset, and the capability view groups cross-benchmark results by capability. Section 5 presents the average scores for both views and the scores on all nine benchmarks.~\cite{ni2025embodied}
\section{Model Results}\label{sec:results}

\subsection{Overall Performance on Embodied-Arena}

We compare Scorpis with 19 representative VLMs on Embodied-Arena. Each panel of Table~\ref{tab:public_leaderboard} presents the top five models by average score; complete results for all 20 models are provided in Appendix~\ref{sec:full_leaderboard}.

Scorpis achieves the highest Avg Scores in both views: 60.89 for capabilities and 66.42 for benchmarks. The corresponding values are 58.95 and 65.14 for ABot-ER-Preview, and 56.96 and 64.03 for Wall-Brain-Preview. These results demonstrate strong aggregate performance across an evaluation that combines question answering, reasoning, and positional outputs.

\begin{table*}[tbp]
\centering
\caption{\textbf{Comparison on Embodied-Arena.} (a) Embodied Capability Evaluation. (b) 2D-Embodied QA Benchmarks. Each panel presents the top five models by its respective average score; complete results for all 20 models are provided in Appendix~\ref{sec:full_leaderboard}.}
\label{tab:public_leaderboard}
\smallskip
\par\smallskip\textbf{(a) Embodied Capability Evaluation}\par\smallskip
{\setlength{\tabcolsep}{2.5pt}%
\renewcommand{\arraystretch}{1.12}%
\fontsize{8}{9.4}\selectfont%
\begin{tabularx}{6.875in}{@{}r>{\raggedright\arraybackslash}Xrrrrrrrr@{}}
\toprule
{\fontsize{7.2}{8.2}\selectfont\bfseries\makecell[r]{\#}} & {\fontsize{7.2}{8.2}\selectfont\bfseries\makecell[l]{Model}} & {\fontsize{7.2}{8.2}\selectfont\bfseries\makecell[r]{Avg\\Score}} & {\fontsize{7.2}{8.2}\selectfont\bfseries\makecell[r]{Object\\Perception}} & {\fontsize{7.2}{8.2}\selectfont\bfseries\makecell[r]{Spatial\\Perception}} & {\fontsize{7.2}{8.2}\selectfont\bfseries\makecell[r]{Temporal\\Perception}} & {\fontsize{7.2}{8.2}\selectfont\bfseries\makecell[r]{Embodied\\Knowledge}} & {\fontsize{7.2}{8.2}\selectfont\bfseries\makecell[r]{Embodied\\Reasoning}} & {\fontsize{7.2}{8.2}\selectfont\bfseries\makecell[r]{Embodied\\Navigation}} & {\fontsize{7.2}{8.2}\selectfont\bfseries\makecell[r]{Embodied\\Task\\Planning}} \\
\midrule
1 & \textbf{Scorpis (Ours)}\newline{\fontsize{6.5}{7.5}\selectfont 2026} & \textbf{60.89} & 64.03 & 69.22 & 56.43 & 69.91 & 54.24 & 49.91 & 62.52 \\
2 & ABot-ER-Preview\newline{\fontsize{6.5}{7.5}\selectfont 2026\enspace\textbar{}\enspace{}AMAP, Alibaba} & 58.95 & 65.35 & 67.27 & 50.59 & 67.79 & 57.00 & 42.98 & 61.71 \\
3 & Wall-Brain-Preview\newline{\fontsize{6.5}{7.5}\selectfont 2026\enspace\textbar{}\enspace{}X Square Robot} & 56.96 & 62.55 & 69.28 & 45.47 & 65.11 & 50.49 & 49.83 & 55.97 \\
4 & RynnBrain-8B\newline{\fontsize{6.5}{7.5}\selectfont 2026\enspace\textbar{}\enspace{}Alibaba-DAMO-Academy} & 55.24 & 64.56 & 70.24 & 50.99 & 52.79 & 51.99 & 45.43 & 50.67 \\
5 & KnowinBrain\newline{\fontsize{6.5}{7.5}\selectfont 2025\enspace\textbar{}\enspace{}KNOWIN} & 55.15 & 61.93 & 65.89 & 54.36 & 60.84 & 52.90 & 37.57 & 52.59 \\
\bottomrule
\end{tabularx}%
}
\par\smallskip\textbf{(b) 2D-Embodied QA Benchmarks}\par\smallskip
{\setlength{\tabcolsep}{2.5pt}%
\renewcommand{\arraystretch}{1.12}%
\fontsize{8}{9.4}\selectfont%
\begin{tabularx}{6.875in}{@{}r>{\raggedright\arraybackslash}Xrrrrrrrrrr@{}}
\toprule
{\fontsize{7.2}{8.2}\selectfont\bfseries\makecell[r]{\#}} & {\fontsize{7.2}{8.2}\selectfont\bfseries\makecell[l]{Model}} & {\fontsize{7.2}{8.2}\selectfont\bfseries\makecell[r]{Avg\\Score}} & {\fontsize{7.2}{8.2}\selectfont\bfseries\makecell[r]{UniEQA}} & {\fontsize{7.2}{8.2}\selectfont\bfseries\makecell[r]{OpenEQA}} & {\fontsize{7.2}{8.2}\selectfont\bfseries\makecell[r]{VSI}} & {\fontsize{7.2}{8.2}\selectfont\bfseries\makecell[r]{ERQA}} & {\fontsize{7.2}{8.2}\selectfont\bfseries\makecell[r]{RoboVQA}} & {\fontsize{7.2}{8.2}\selectfont\bfseries\makecell[r]{Where2\\Place}} & {\fontsize{7.2}{8.2}\selectfont\bfseries\makecell[r]{EmbSpatial}} & {\fontsize{7.2}{8.2}\selectfont\bfseries\makecell[r]{Cosmos}} & {\fontsize{7.2}{8.2}\selectfont\bfseries\makecell[r]{VABench-\\Point}} \\
\midrule
1 & \textbf{Scorpis (Ours)}\newline{\fontsize{6.5}{7.5}\selectfont 2026} & \textbf{66.42} & 52.28 & 63.27 & 64.22 & 46.80 & 71.41 & 77.86 & 83.68 & 68.62 & 69.67 \\
2 & ABot-ER-Preview\newline{\fontsize{6.5}{7.5}\selectfont 2026\enspace\textbar{}\enspace{}AMAP, Alibaba} & 65.14 & 51.68 & 67.91 & 59.85 & 44.35 & 73.74 & 76.11 & 83.85 & 65.96 & 62.79 \\
3 & Wall-Brain-Preview\newline{\fontsize{6.5}{7.5}\selectfont 2026\enspace\textbar{}\enspace{}X Square Robot} & 64.03 & 42.32 & 62.26 & 68.62 & 45.37 & 66.74 & 78.57 & 80.99 & 61.11 & 70.33 \\
4 & Embodied-R1.5\newline{\fontsize{6.5}{7.5}\selectfont 2025\enspace\textbar{}\enspace{}Tianjin University} & 63.33 & 40.90 & 62.96 & 55.09 & 44.50 & 70.13 & 77.00 & 76.43 & 68.63 & 74.33 \\
5 & KnowinBrain\newline{\fontsize{6.5}{7.5}\selectfont 2025\enspace\textbar{}\enspace{}KNOWIN} & 61.31 & 47.01 & 56.05 & 67.69 & 41.00 & 63.01 & 73.00 & 79.78 & 52.94 & 71.33 \\
\bottomrule
\end{tabularx}%
}

\end{table*}

\subsection{Capability Profile and Cross-Benchmark Performance}

Among the compared models, Scorpis ranks first in temporal perception, embodied knowledge, embodied navigation, and embodied task planning, and places in the top three in the remaining categories. Relative to ABot-ER-Preview, Scorpis scores 5.84 points higher in temporal perception and 6.93 points higher in embodied navigation. This profile shows that the aggregate lead spans multiple dimensions of embodied understanding, with particularly strong performance on questions involving temporal relations and navigation judgments.

The benchmark view further demonstrates Scorpis's competitiveness across different tasks. It places in the top two on six of the nine benchmarks: first on UniEQA and ERQA, and second on RoboVQA, Where2Place, EmbSpatial, and Cosmos. These results span open-ended question answering, multiple-choice reasoning, and two-dimensional position prediction, demonstrating that a single model can address diverse embodied task requirements and supporting our goal of jointly developing embodied question answering, reasoning, and spatial grounding.
\section{Empirical Analysis of Capability Integration}\label{sec:analysis}

Capability integration requires a single model to acquire specialized competence while retaining existing task performance. We examine this problem at three levels: data determine task exposure and supervision format; parameter merging directly combines endpoints with different capabilities; and teacher supervision constrains internal representations along the student's own generated trajectories. We compare supervision mixtures and merging implementations, and track task-level performance during replay and distillation to examine the relationship between specialized gains and cross-task capability retention.

\subsection{Data: Supervision Design and Task Composition}

Comparisons of supervision formats support the choice-based supervision used by ECT in reasoning adaptation. ECT supplies visual observations, a question, and confusable candidates, and trains the model to predict the correct option letter. In a three-seed Qwen3.5-4B comparison with shared questions and correct answers, training the model to predict answer text when candidates are provided improves the nine-benchmark mean by 1.11 points compared with predicting the same answer text without candidates. Switching to the correct option letter as the target adds another 1.16 points, reaching 57.29. Both candidate information and output targets therefore affect adaptation, supporting our use of choice-based decision supervision. Full comparisons of supervision formats, distractors, and models appear in Appendix E.1.

Both forms of specialized adaptation yield improvements across tasks. Relative to the shared foundation $F$, the reasoning expert $F_{\mathrm{R}}$ and scene expert $F_{\mathrm{S}}$ raise the nine-benchmark mean from 63.99 to 65.11 and 65.40, respectively, with each improving seven benchmarks. The largest gains are on ERQA for the reasoning expert (+5.84 points) and OpenEQA for the scene expert (+4.63 points). Each also declines on two benchmarks, with different patterns of gains and losses across tasks, revealing cross-task trade-offs during specialization. Full task-level results appear in Appendix C.

Joint training examines how task coverage shapes the resulting capability mix. Joint training on embodied reasoning and scene question-answering data achieves a nine-benchmark mean of 64.56 after three epochs. The recipe that additionally includes placement and pointing data reaches 65.16, with gains of 2.14 points on Where2Place and 1.00 on VABench-Point. The recipe with localization supervision achieves stronger localization performance, consistent with its added task coverage. Sample counts and learning-rate schedules also differ between the runs, so the observed gains reflect differences between complete training recipes.

Sequential replay tests whether replaying more reasoning examples better preserves capabilities while learning scene question answering. Four runs start from the same reasoning expert, hold scene-QA exposure per epoch fixed, and increase the proportion of reasoning examples in the training mixture from 25\% to 66.67\%. The 25\% run reaches the highest observed mean, 65.46, at epoch two; the run with the largest proportion achieves neither the best overall performance nor the highest score on the embodied reasoning benchmark ERQA. This proportion therefore has a non-monotonic relationship with capability retention in these runs. Higher proportions also introduce additional parameter updates, intertwining the effects of task composition and optimization history.

Capabilities do not improve synchronously during replay training. Continuing the run with 25\% reasoning examples from epoch two to three improves ERQA and OpenEQA by 0.56 and 0.16 points, respectively, but reduces Where2Place by 3.33 points and the nine-benchmark mean by 0.58. These results show that continued gains on some QA tasks can accompany declining localization performance, so specialized improvements do not necessarily translate into better overall performance. Expert-level results, full replay trajectories, and training budgets appear in Appendix C.

\subsection{Parameters: Merge Implementations and Cross-task Transfer}

Parameter merging examines whether capabilities can be integrated by directly combining weights. We hold the shared foundation $F$ and an early pointing-adapted model fixed as endpoints and compare three implementations at nominal weights of 0.8:0.2. Full-weight linear interpolation, core-space sign-consistent merging (Core-TIES), and sparsification-based merging (DARE) achieve nine-benchmark means of 64.19, 63.95, and 55.97, respectively. Their parameter representations, sparsity levels, and low-rank output configurations differ, so these scores evaluate complete merging recipes. Despite sharing endpoints and nominal weights, these implementations yield substantially different performance, showing that merging full weights and low-rank parameters can have different empirical effects.~\cite{yadav2023ties,yu2024language}

Recipes with similar aggregate scores can retain different strengths. Linear interpolation and Core-TIES differ by only about 0.24 points in the mean, yet the former is 1.51 points higher on UniEQA and the latter is 1.33 points higher on VABench-Point. Similar aggregate scores can therefore correspond to different question-answering and localization profiles, with the merging implementation shifting the balance between these capabilities.

Coefficient experiments further show that an expert increment depends on the model parameters to which it is added. Increasing the foundation weight in an interpolation between the original backbone and the shared foundation raises VABench-Point from 62.67 to 70.67 while reducing UniEQA from 47.72 to 44.32. Adding a reasoning-expert increment to one interpolated model improves ERQA by 4.25 points and reduces VABench-Point by 2.67. The effect of an expert increment thus depends on the parameter combination to which it is applied and its weight; transferring specialized gains through merging can still incur losses in localization. Full merging definitions, configurations, and coefficient experiments appear in Appendix D.

\subsection{Teachers: Representation Constraints and Distillation Trajectories}

We examine how performance across tasks changes during multi-teacher distillation. The student starts from the reasoning expert, while the scene expert and original backbone provide representation targets for scene-QA and mixed embodied prompts, respectively, on the student's own responses. With the training recipe fixed, we compare task scores across rollout iterations to examine whether question answering, reasoning, and localization change synchronously during continued distillation.

Results at rollout iterations 40, 80, and 120 show that task improvements are asynchronous. The nine-benchmark mean reaches 66.42 at iteration 80, a gain of 0.45 points over iteration 40. Continuing to iteration 120 improves ERQA and OpenEQA by 2.45 and 1.61 points, but reduces Where2Place and VABench-Point by 2.86 and 1.34 points, lowering the mean by 0.53. Iteration 80 consequently achieves the highest mean among these three checkpoints, although further training continues to improve some QA tasks. This trajectory exposes the practical trade-off between post-training gains and cross-task retention.

Trade-offs also occur within a benchmark. From iteration 40 to 120, the UniEQA score increases by 0.40 points: world knowledge and open-loop planning improve by 2.22 and 1.83 points, respectively, while object-state judgment declines by 1.07. Thus, an overall gain on a single benchmark can coexist with divergent changes in its constituent capabilities. Full checkpoint results, trajectories, and capability changes appear in Appendix B.

\subsection{Integrated Findings}

Across the three studies, acquiring specialized capabilities does not always coincide with retaining other capabilities. Replaying more reasoning examples yields no monotonic benefit; parameter merges with similar aggregate scores exhibit different question-answering and localization profiles; and continued multi-teacher distillation can improve some QA scores while reducing localization performance. Data composition, parameter composition, and representation supervision thus each reshape the capability profiles of embodied models, producing gains and losses across tasks.
\section{Weaknesses and Conclusion}\label{sec:conclusion}

Our evaluation focuses on offline embodied understanding; closed-loop robotic performance and general-purpose capability retention remain untested. Open-ended scene question answering and video spatial understanding also leave room for improvement. Most construction experiments use a single random seed, and some comparisons differ in data, training budgets, or merging implementations, so they assess complete recipes. The final checkpoint was selected using the nine test benchmarks; generalization to independent tasks remains to be evaluated.

We present Scorpis, an embodied vision-language model that combines multisource embodied supervision, choice-based reasoning adaptation, scene question-answering training, and multi-teacher representation distillation to support question answering, reasoning, and spatial grounding. Scorpis achieves the highest average scores among the compared models in both Embodied-Arena evaluation views. Experiments on data composition, parameter merging, and teacher distillation characterize how construction choices affect specialized gains and cross-task capability retention, providing empirical guidance for post-training embodied models. We plan to release model weights to support further research.
\FloatBarrier
\section*{LLM Usage Statement}
OpenAI ChatGPT/Codex assisted with manuscript organization, Chinese--English
translation, language editing, literature search, extraction and checking of
experimental results, figure preparation, and LaTeX typesetting.
\clearpage

\onecolumn

\appendix

\section{Evaluation Benchmarks and Settings}

\begin{table*}[tbp]
\centering
\caption{\textbf{Evaluation benchmarks and input/output formats.} Counts refer to the evaluation subsets used in this paper, totaling 18,915 items. Evaluation objectives and scoring methods are described below~\cite{ni2025embodied}.}
\label{tab:protocol_table}
\smallskip
{\setlength{\tabcolsep}{4pt}
\renewcommand{\arraystretch}{1.12}\footnotesize
\begin{tabularx}{\linewidth}{@{}>{\raggedright\arraybackslash}p{.92in} r >{\raggedright\arraybackslash}X >{\raggedright\arraybackslash}p{1.75in}@{}}
\toprule
\textbf{Benchmark} & \textbf{Items} & \textbf{Observations and questions} & \textbf{Response format} \\
\midrule
RoboVQA & 1,921 & A task-execution video or ordered frames, with a natural-language question. & A natural-language answer. \\
VSIBench & 5,130 & An egocentric indoor-scene video and a question, with candidates for multiple-choice items. & A numerical answer or a selected option. \\
OpenEQA & 1,636 & An observation history and an open-ended question; we use prerecorded scene observations. & An open-vocabulary natural-language answer. \\
Where2Place & 100 & A real-world scene image and a placement instruction expressed through spatial relations. & A two-dimensional image location; we predict one point per item. \\
ERQA & 400 & One or more images, a question, and candidate answers. & A single option letter. \\
UniEQA & 5,278 & Scene images or an observation sequence, with an open-ended question. & A natural-language answer. \\
EmbSpatial & 3,640 & A scene image, a spatial-relation question, and candidate answers. & A selected answer. \\
Cosmos & 510 & A video, task context, and a multiple-choice question. & A final selected option. \\
VABench-Point & 300 & A manipulation-scene image and a natural-language task instruction. & A two-dimensional image location; we predict one point per item. \\
\bottomrule
\end{tabularx}
}
\end{table*}

\FloatBarrier

\paragraph{RoboVQA} Assesses task understanding in long-horizon activities, including process description, success recognition, action feasibility, future prediction, and high-level planning. We examine these capabilities through offline question answering. We use a model judge to assess semantic correctness and aggregate task-category scores.~\cite{ni2025embodied,sermanet2024robovqa}

\paragraph{VSIBench} Assesses the ability to remember and reason about spatial layouts from sequential observations, covering object counts, sizes, distances, directions, room size, routes, and appearance order. Accuracy for multiple-choice items; mean relative accuracy for numerical items, measured across relative-error tolerances.~\cite{yang2025thinking}

\paragraph{OpenEQA} Assesses whether a model understands an observed real-world environment well enough to answer natural-language questions about objects, attributes, states, locations, and environmental knowledge. A large language model evaluates semantic correctness against reference answers.~\cite{majumdar2024openeqa}

\paragraph{Where2Place} Assesses language-conditioned free-space localization: the model must use reference objects and spatial relations to identify a region satisfying a placement instruction. The proportion of predicted points falling inside the annotated target region.~\cite{yuan2024robopoint}

\paragraph{ERQA} Assesses embodied reasoning relevant to real-world robot interaction, covering spatial, action, state, trajectory, pointing, multi-view, and task understanding. Accuracy of the selected answer against the reference option.~\cite{team2025gemini}

\paragraph{UniEQA} Assesses embodied environment understanding across object, spatial, temporal, common-sense, and task-related questions, supporting analysis of performance across capability dimensions. A large language model evaluates semantic correctness; scores are aggregated by capability dimension.~\cite{ni2025embodied}

\paragraph{EmbSpatial} Assesses spatial understanding from the observer's perspective through six relations: above, below, left, right, near, and far. Multiple-choice accuracy.~\cite{du2024embspatial}

\paragraph{Cosmos} We use a five-domain embodied-reasoning evaluation subset from Cosmos-Reason1 to assess task completion, action feasibility, and next-action prediction in manipulation and driving scenarios. Multiple-choice accuracy, aggregated across data domains.~\cite{azzolini2025cosmos}

\paragraph{VABench-Point} Assesses task-conditioned localization of interaction sites, requiring the model to map a language goal to an image region suitable for the intended action. The proportion of predicted points inside the annotated target region; we use target bounding boxes for this test.~\cite{ni2025embodied}

Capability-integration experiments measure aggregate performance using an equal-weight mean over nine benchmarks and analyze task trade-offs through individual benchmark scores. Joint-training and replay experiments share scoring settings. The multi-teacher trajectory compares complete nine-benchmark evaluations after rollout iterations 40, 80, and 120 of the same run. Models, training budgets, and checkpoints are specified in Section 6 and below; the scoring settings are detailed next.

For joint-training and replay experiments, RoboVQA uses gpt-4o-mini judgments and macro-averages ten task categories. OpenEQA uses gpt-4o and aggregates eight times the seven-category macro-average plus the all-example micro-average, divided by nine. Both map ratings of 1--5 to 0--100. UniEQA uses three gpt-4o-mini judgments and macro-averages 12 capability dimensions. VSIBench merges directional subcategories before averaging eight task groups and uses inclusive relative-error thresholds for numerical questions. Where2Place converts predicted points to integers, clips them to image bounds, and macro-averages seen and unseen groups. ERQA macro-averages eight categories; EmbSpatial uses example accuracy; Cosmos macro-averages five domains; and VABench-Point measures per-example single-point target-box accuracy.

Expert and parameter-merging experiments use strict relative-error thresholds for numerical VSIBench questions and an example-level micro-average for Cosmos. For the multi-teacher trajectory, RoboVQA and OpenEQA judges use temperature zero and return both scores and rationales.

\FloatBarrier

\section{Multi-Teacher Training and Capability Analysis}\label{sec:multiteacher_analysis}

\FloatBarrier

\subsection{Multi-Teacher Training Trajectories}

The following results evaluate rollout iterations 40, 80, and 120 of the same multi-teacher training run. Task-level scores and the mean over nine benchmarks characterize how capabilities change during training.

The multi-teacher model M uses fixed domain teachers, routing 1,915 mixed embodied prompts to Qwen3-VL-8B-Instruct and 2,000 scene question-answering prompts to the scene expert $F_{\mathrm{S}}$. The scene prompts are sampled from the expert's training set. The student samples two responses per prompt, and the two domains receive equal base weights in the representation loss. Teachers provide hidden representations at response token positions along the same student sequences. This design applies teacher influence to states actually visited by the student and matches specialization to inputs through domain routing.

\begin{table}[htbp]
\centering
\caption{\textbf{Nine-benchmark results of the primary model and intermediate checkpoints.} Nine-benchmark results after 40, 80, and 120 MOPRD rollout iterations. The model at rollout iteration 80 achieves the highest mean score.}
\label{tab:model_results}
\smallskip
{\setlength{\tabcolsep}{5pt}
\renewcommand{\arraystretch}{1.12}\small
\begin{tabular}{@{}lrrr@{}}
\toprule
\textbf{Benchmark} & \textbf{M40} & \textbf{M80} & \textbf{M120} \\
\midrule
RoboVQA & 70.24 & 71.41 & 70.03 \\
VSIBench & 63.88 & 64.22 & 64.34 \\
OpenEQA & 64.75 & 63.27 & 64.88 \\
Where2Place & 76.00 & 77.86 & 75.00 \\
ERQA & 48.00 & 46.80 & 49.25 \\
UniEQA & 49.77 & 52.28 & 50.18 \\
EmbSpatial & 83.71 & 83.68 & 83.90 \\
Cosmos & 68.04 & 68.62 & 67.06 \\
VABench-Point & 69.33 & 69.67 & 68.33 \\
\midrule
\textbf{Mean9} & \textbf{65.9687} & \textbf{66.42} & \textbf{65.8856} \\
\bottomrule
\end{tabular}
}
\end{table}

From rollout iteration 40 to 80, the nine-benchmark mean increases from 65.9687 to 66.42, a gain of 0.45 points. UniEQA, Where2Place, and RoboVQA improve by 2.51, 1.86, and 1.17 points, respectively, while ERQA and OpenEQA decline by 1.20 and 1.48. Continuing from iteration 80 to 120 improves ERQA and OpenEQA by 2.45 and 1.61 points, but reduces Where2Place, UniEQA, and VABench-Point by 2.86, 2.10, and 1.34 points, respectively. The mean falls to 65.8856, a decline of 0.53 points. Iteration 80 achieves the best overall performance, while continued distillation further changes the balance across tasks.

\begin{figure*}[htbp]
\centering
\iflatexml\includegraphics[width=\linewidth]{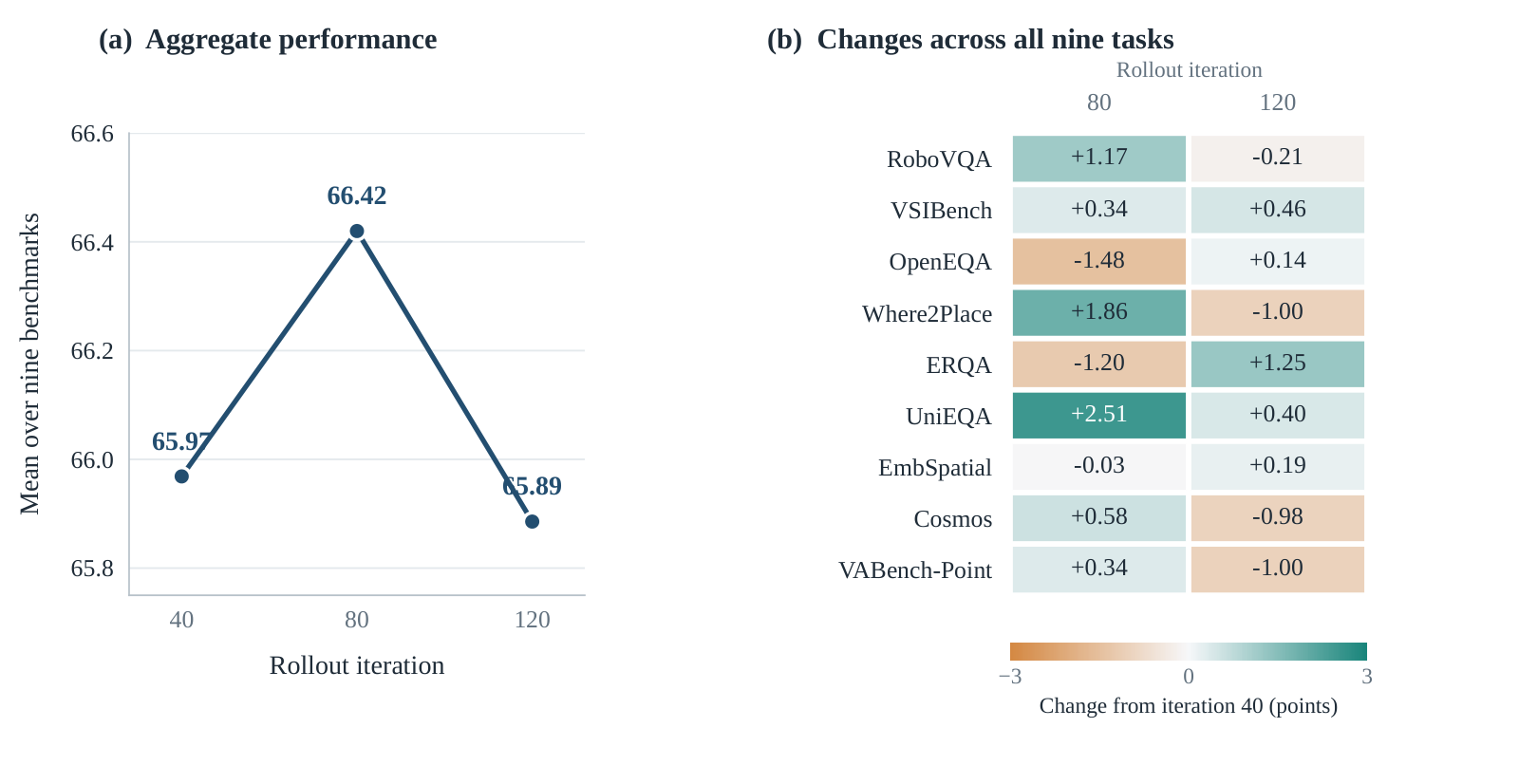}\else\includegraphics[width=\linewidth]{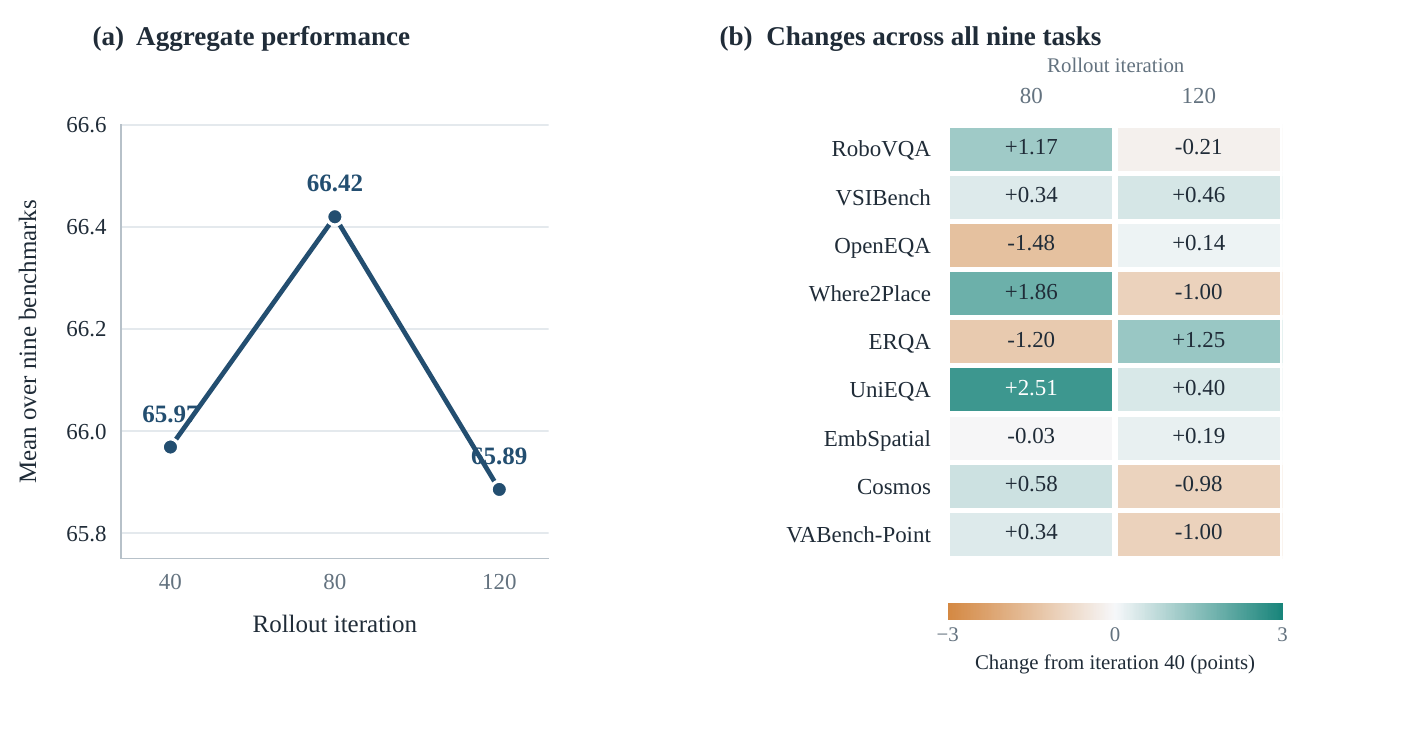}\fi
\caption{\textbf{Aggregate performance and nine-task changes during multi-teacher training.} (a) Mean over nine benchmarks after 40, 80, and 120 MOPRD rollout iterations. (b) Changes on all nine tasks at iterations 80 and 120 relative to iteration 40. The heatmap color scale is centered at zero, with positive values indicating improvement.}
\label{fig:moprd_trajectory}
\end{figure*}

These changes also occur within a benchmark. From rollout iteration 40 to 120, the UniEQA score increases by 0.40 points, with gains of 2.22 in world knowledge and 1.83 in open-loop planning, while object-state judgment declines by 1.07. An overall gain on a single benchmark can therefore coexist with internal capability trade-offs.

\FloatBarrier

\subsection{Question-Answer Examples}

We present four question-answering examples to illustrate model behavior. In these examples, the model correctly answers questions about action order and object location, but makes errors when judging whether a microwave is closed and whether a laundry hamper is full. The figure shows the corresponding visual inputs, questions, model responses, and reference answers to illustrate successful and unsuccessful predictions across tasks.

\begin{figure*}[htbp]
\centering
\iflatexml\includegraphics[width=\linewidth]{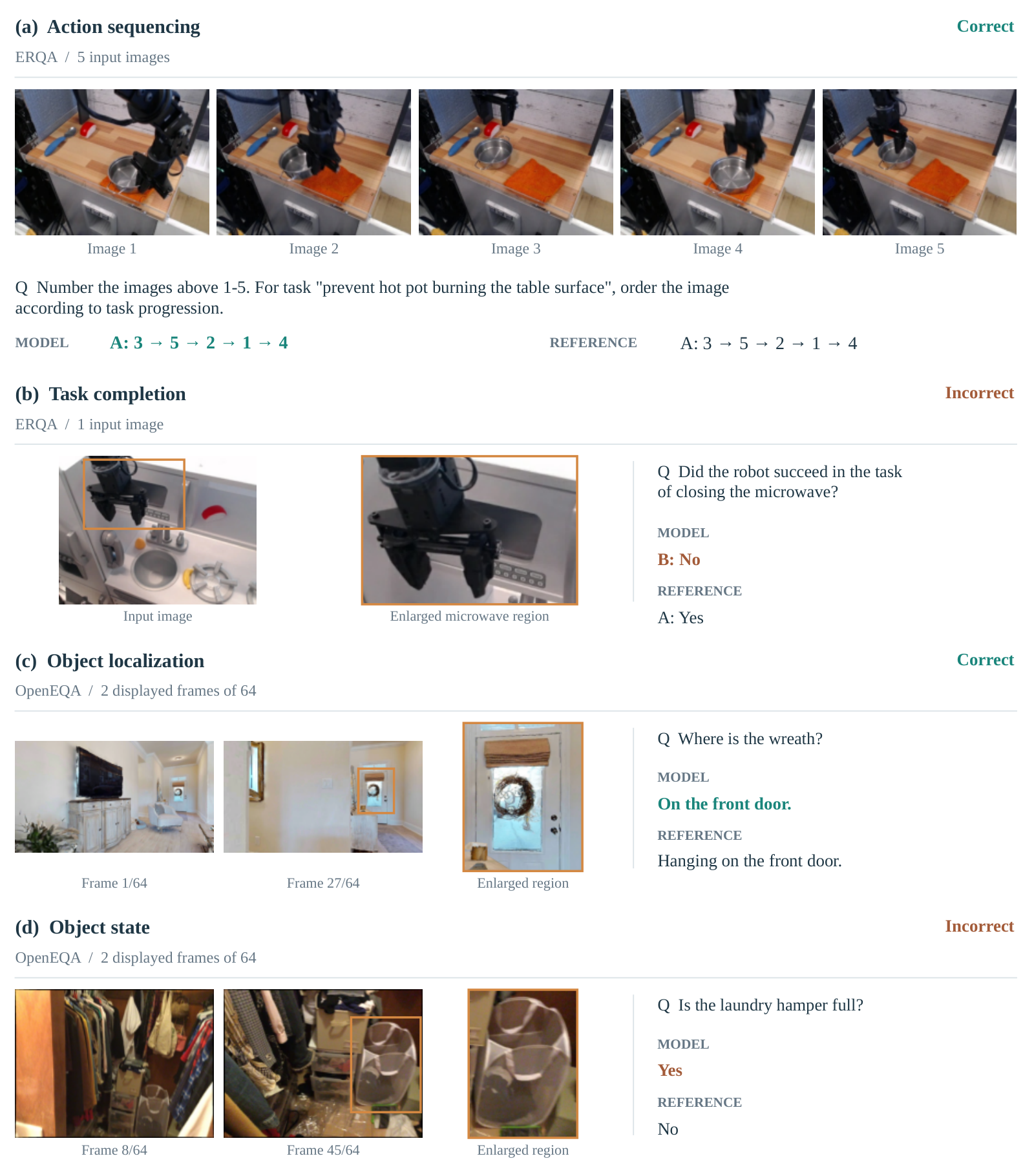}\else\includegraphics[width=\linewidth]{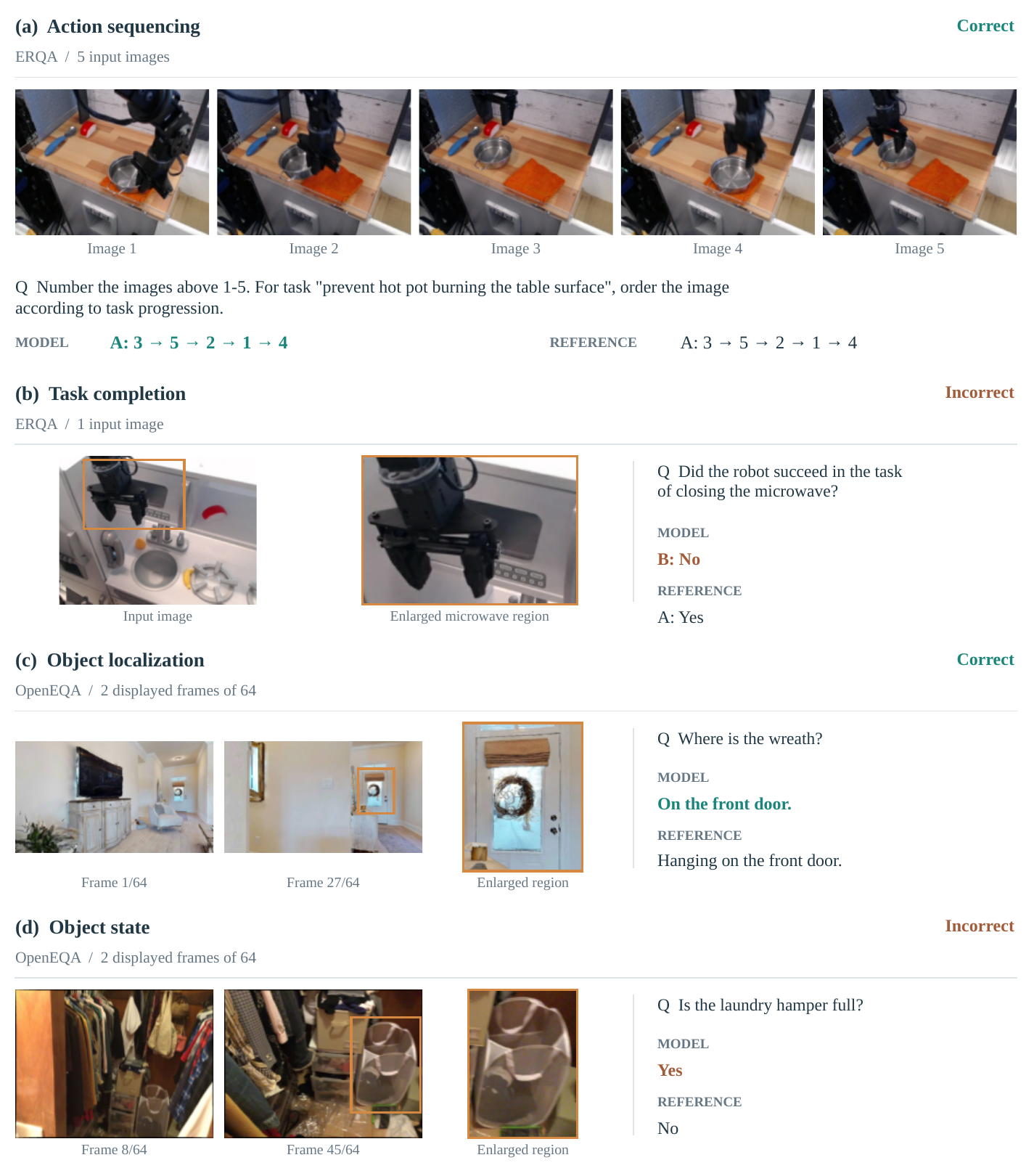}\fi
\caption{\textbf{Examples of action sequencing, task completion, object localization, and state judgment.} The five ERQA observations in (a) retain their original input order; each OpenEQA case shows two frames from its 64-frame input. Each case includes the question, model response, and reference answer. Orange boxes and enlarged crops are manual presentation annotations that identify the image regions referenced by the questions.}
\label{fig:qualitative_cases}
\end{figure*}

\FloatBarrier

\subsection{Summary of Capability-Integration Findings}

\begin{table*}[htbp]
\centering
\caption{\textbf{Empirical findings on capability integration.} Data composition, parameter merging, and teacher distillation exhibit distinct patterns of gains and losses across tasks.}
\label{tab:integration_summary}
\smallskip
{\setlength{\tabcolsep}{4pt}
\renewcommand{\arraystretch}{1.12}\small
\begin{tabularx}{\linewidth}{@{}>{\raggedright\arraybackslash}p{.95in} >{\raggedright\arraybackslash}X >{\raggedright\arraybackslash}X >{\raggedright\arraybackslash}X@{}}
\toprule
\textbf{Level} & \textbf{Design choices} & \textbf{Observed behavior} & \textbf{Interpretation} \\
\midrule
Data composition & Supervision format, task mixture, exposure, updates & Replay and longer training produce non-monotonic gains & Replay gains vary across training stages \\
Parameter merging & Endpoints, coefficients, representation, sparsity & Merging configurations alter performance across tasks & Similar means can reflect different task strengths \\
Teacher distillation & Student initialization, domain teachers, objective, rollout iterations & Aggregate and individual-task optima occur at different checkpoints & Gains in some QA tasks accompany localization declines \\
\bottomrule
\end{tabularx}
}
\end{table*}

\FloatBarrier

\section{Data Composition: Detailed Results and Training Budgets}\label{sec:data_experiments}

\FloatBarrier

\subsection{Expert Capability Profiles}

Task-level results reveal complementary capability profiles across the expert models. Let $F$ denote the shared embodied foundation model, and $F_{\mathrm{R}}$ and $F_{\mathrm{S}}$ the embodied reasoning expert and the scene expert, respectively. Their training datasets are constructed around the capability requirements of the embodied foundation model. Relative to $F$, $F_{\mathrm{R}}$ gains 5.84 points on ERQA and 2.14 on Where2Place, while losing 1.57 on EmbSpatial and 0.71 on VSIBench. $F_{\mathrm{S}}$ gains 4.63 on OpenEQA and 1.82 on VSIBench, while losing 0.99 on RoboVQA and 0.69 on EmbSpatial. Both improve seven benchmarks and decline on two, raising the mean from 63.9887 for $F$ to 65.1109 and 65.3992, respectively. Specialization produces different improvement directions, making task structure central to integration.

\begin{figure*}[htbp]
\centering
\iflatexml\includegraphics[width=0.94\linewidth]{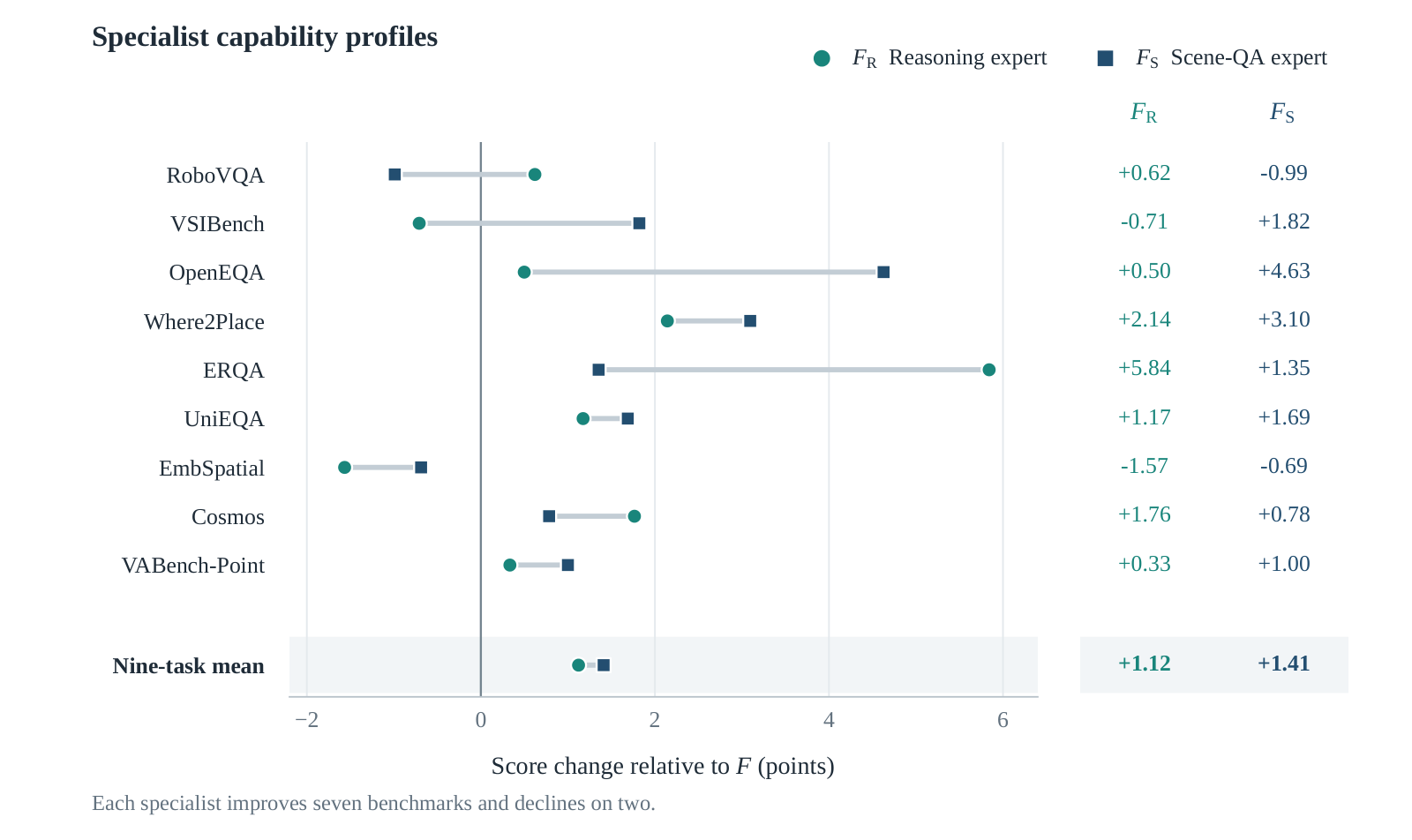}\else\includegraphics[width=0.94\linewidth]{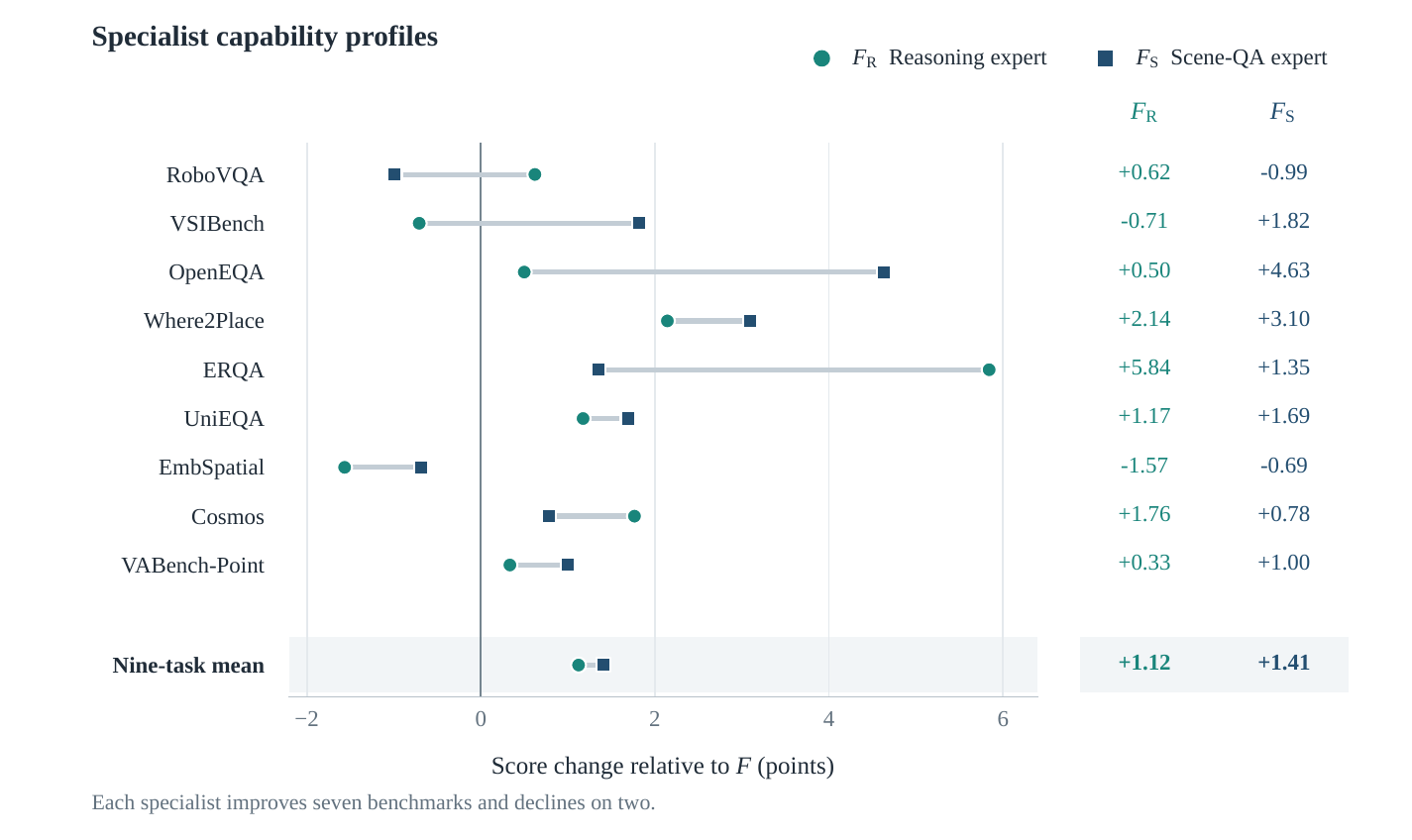}\fi
\caption{\textbf{Cross-task changes from specialist adaptation.} Each row compares the score changes of the embodied reasoning expert $F_{\mathrm{R}}$ and the scene expert $F_{\mathrm{S}}$ relative to the shared embodied foundation $F$. The bottom row shows the mean change over all nine benchmarks. Each expert improves seven benchmarks and declines on two, with mean gains of 1.12 and 1.41 points, respectively.}
\label{fig:expert_deltas}
\end{figure*}

\FloatBarrier

\subsection{Joint Training and Sequential Replay}

Six runs of joint training and replay provide 18 checkpoints with complete nine-benchmark evaluation using common scoring settings within this group. These experiments use 6,507 unique scene question-answering examples. Two-way joint training combines embodied reasoning and scene question-answering data, while three-way training additionally includes placement and pointing data. After three epochs, their means are 64.5564 and 65.1594. The three-way run reaches 80.95 on Where2Place and 71.33 on VABench-Point, compared with 78.81 and 70.33 for the two-way run. This pattern is consistent with additional spatial-localization supervision influencing the targeted capabilities. Samples per epoch and learning-rate schedules also differ, so these results measure the effects of the complete training recipes.

Two-way and three-way joint training both start from the shared foundation $F$ and run for three epochs, comprising 939 and 1,413 updates, respectively. Replay starts from reasoning expert $F_{\mathrm{R}}$ at a learning rate of 5 $\times$ $10^{-6}$ and global batch size 32, completing 816--1,836 updates as the proportion of reasoning examples in the training mixture changes. Full task-level results and budgets appear in the appendix.

\begin{table*}[htbp]
\centering
\caption{\textbf{Three training recipes.} Mean over nine benchmarks. Initialization and budgets are listed to describe the implemented construction recipes and their training trajectories.}
\label{tab:joint_training}
\smallskip
{\setlength{\tabcolsep}{4pt}
\renewcommand{\arraystretch}{1.12}\footnotesize
\begin{tabularx}{\linewidth}{@{}>{\raggedright\arraybackslash}X crrrrrr@{}}
\toprule
\textbf{Recipe} & \textbf{Init.} & \textbf{Epoch 1} & \textbf{Epoch 2} & \textbf{Epoch 3} & \textbf{Updates} & \textbf{LR} & \textbf{Batch} \\
\midrule
Joint reasoning + scene QA & $F$ & 63.8384 & 63.7710 & 64.5564 & 939 & 1e-05 & 64 \\
Sequential adaptation + 25\% replay & $F_{\mathrm{R}}$ & 65.0070 & 65.4581 & 64.8790 & 816 & 5e-06 & 32 \\
Reasoning + scene QA + pointing & $F$ & 65.0461 & 64.8704 & 65.1594 & 1413 & 1e-05 & 64 \\
\bottomrule
\end{tabularx}
}
\end{table*}

Four sequential replay runs start from the same embodied reasoning expert $F_{\mathrm{R}}$, fix scene question-answering exposure at 6,528 sampled items per epoch, and set the proportion of reasoning examples in the training mixture to 25\%, 40\%, 50\%, and 66.67\%. The corresponding reasoning pools contain 2,169, 4,338, 6,507, and 10,000 examples, respectively. All use rank-384 low-rank adaptation, a learning rate of 5$\times$$10^{-6}$, a global batch of 32, and seed 42. Replaying more reasoning examples raises the three-epoch update counts to 816, 1,020, 1,224, and 1,836. This comparison therefore asks whether more training on previously learned tasks helps at fixed exposure to the new task, while also incorporating the effect of additional optimization steps.

The replay curves show clear non-monotonicity. With reasoning examples making up 25\% of the training mixture, the three epoch means are 65.0070, 65.4581, and 64.8790, peaking at epoch two. The 40\%, 50\%, and 66.67\% runs begin at 65.1669, 64.8959, and 65.3648, then decline to 64.4225, 64.1515, and 64.5634 by epoch three. On ERQA, the first-epoch evaluation scores are 45.48, 46.78, 45.79, and 44.44 in the same ratio order. The run with the largest proportion of reasoning examples yields neither the highest nine-benchmark mean nor the highest score on the embodied reasoning benchmark ERQA.

\begin{figure*}[htbp]
\centering
\iflatexml\includegraphics[width=\linewidth]{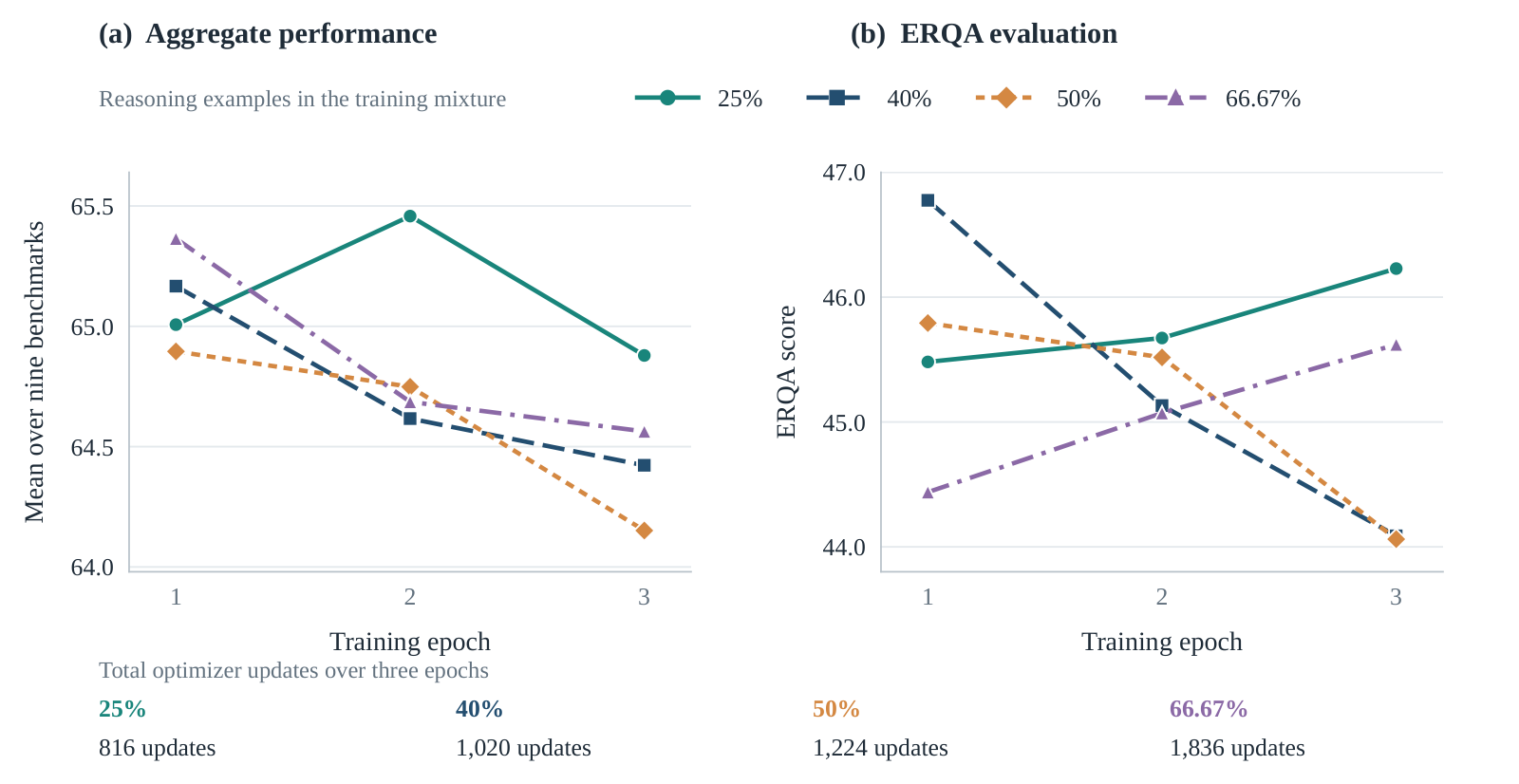}\else\includegraphics[width=\linewidth]{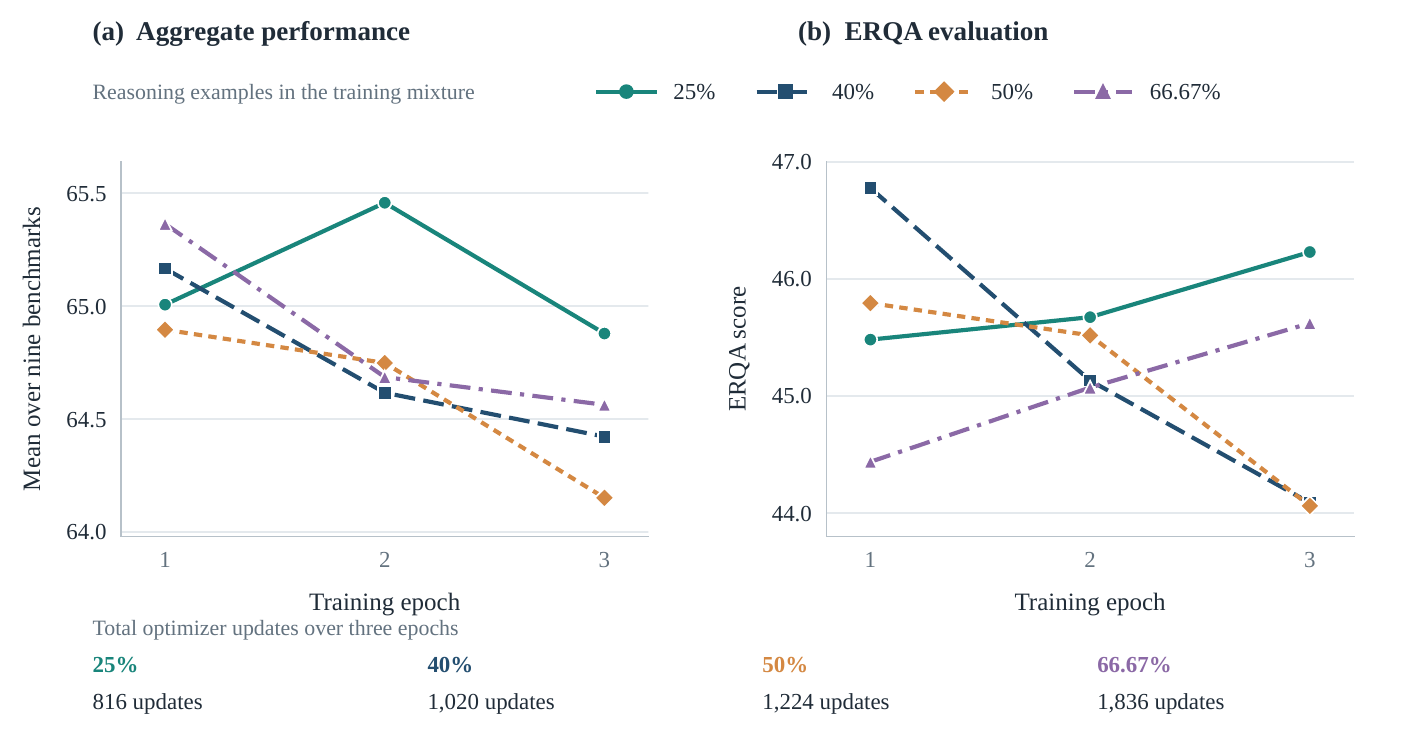}\fi
\caption{\textbf{Performance across replay shares and training epochs.} (a) Mean over nine benchmarks. (b) ERQA score. All runs start from the embodied reasoning expert $F_{\mathrm{R}}$, with a learning rate of $5\times10^{-6}$, a global batch size of 32, and 6,528 sampled examples of scene question answering per epoch. Reasoning examples make up 25\%, 40\%, 50\%, and 66.67\% of the training mixture, with 816, 1,020, 1,224, and 1,836 optimizer updates over three epochs, respectively.}
\label{fig:replay_curves}
\end{figure*}

The transition from epoch two to three in the run with 25\% reasoning examples further illustrates cross-task trade-offs: ERQA improves by 0.56 points and OpenEQA by 0.16, while Where2Place falls by 3.33 and VABench-Point by 1.00, reducing the nine-benchmark mean by 0.58. This pattern shows that continued gains in question answering can accompany declines in localization.

\FloatBarrier

\subsection{Full Task-Level Results and Budgets}

\FloatBarrier

Results from all three epochs of six training configurations, totaling 18 checkpoints evaluated with the same scoring settings.

\begin{table*}[htbp]
\centering\small
\caption{Full results of joint training and replay, panel A. All checkpoints share scoring settings.}
\label{tab:all-runs-a}
\setlength{\tabcolsep}{3.5pt}
\begin{tabularx}{\textwidth}{>{\raggedright\arraybackslash}Xrrrrrrr}
\toprule
Recipe & Epoch & Mean9 & RoboVQA & VSI & OpenEQA & W2P & ERQA \\
\midrule
Joint & 1 & 63.8384 & 69.37 & 61.17 & 65.30 & 75.48 & 45.77 \\
Joint & 2 & 63.7710 & 69.53 & 61.18 & 64.90 & 73.81 & 44.33 \\
Joint & 3 & 64.5564 & 69.08 & 61.16 & 64.11 & 78.81 & 44.58 \\
Replay 25\% & 1 & 65.0070 & 70.48 & 62.70 & 65.39 & 76.90 & 45.48 \\
Replay 25\% & 2 & 65.4581 & 70.52 & 62.40 & 65.32 & 78.57 & 45.67 \\
Replay 25\% & 3 & 64.8790 & 70.11 & 62.38 & 65.49 & 75.24 & 46.23 \\
Joint + pointing & 1 & 65.0461 & 68.79 & 63.02 & 65.79 & 79.52 & 44.90 \\
Joint + pointing & 2 & 64.8704 & 69.24 & 62.57 & 65.40 & 76.67 & 45.67 \\
Joint + pointing & 3 & 65.1594 & 68.98 & 62.31 & 64.51 & 80.95 & 47.09 \\
Replay 40\% & 1 & 65.1669 & 69.86 & 62.65 & 64.83 & 77.14 & 46.78 \\
Replay 40\% & 2 & 64.6167 & 70.30 & 62.26 & 65.57 & 75.48 & 45.13 \\
Replay 40\% & 3 & 64.4225 & 70.07 & 62.37 & 64.94 & 76.19 & 44.09 \\
Replay 50\% & 1 & 64.8959 & 70.34 & 62.28 & 65.56 & 75.48 & 45.79 \\
Replay 50\% & 2 & 64.7488 & 70.35 & 61.98 & 65.29 & 75.48 & 45.52 \\
Replay 50\% & 3 & 64.1515 & 70.14 & 61.95 & 64.77 & 75.48 & 44.06 \\
Replay 66.67\% & 1 & 65.3648 & 69.86 & 62.24 & 66.16 & 79.29 & 44.44 \\
Replay 66.67\% & 2 & 64.6862 & 70.10 & 61.66 & 65.18 & 75.48 & 45.07 \\
Replay 66.67\% & 3 & 64.5634 & 69.85 & 61.89 & 64.59 & 76.19 & 45.62 \\
\bottomrule
\end{tabularx}
\end{table*}

\begin{table*}[htbp]
\centering\small
\caption{Full results of joint training and replay, panel B. All checkpoints share scoring settings.}
\label{tab:all-runs-b}
\setlength{\tabcolsep}{3.5pt}
\begin{tabularx}{\textwidth}{>{\raggedright\arraybackslash}Xrrrrrr}
\toprule
Recipe & Epoch & Mean9 & UniEQA & EmbSp. & Cosmos & VABench-Point \\
\midrule
Joint & 1 & 63.8384 & 45.53 & 79.95 & 63.65 & 68.33 \\
Joint & 2 & 63.7710 & 44.38 & 81.48 & 63.33 & 71.00 \\
Joint & 3 & 64.5564 & 44.02 & 81.65 & 67.25 & 70.33 \\
Replay 25\% & 1 & 65.0070 & 44.68 & 82.97 & 67.80 & 68.67 \\
Replay 25\% & 2 & 65.4581 & 44.95 & 82.88 & 67.80 & 71.00 \\
Replay 25\% & 3 & 64.8790 & 44.86 & 82.61 & 67.00 & 70.00 \\
Joint + pointing & 1 & 65.0461 & 45.20 & 82.86 & 65.67 & 69.67 \\
Joint + pointing & 2 & 64.8704 & 44.46 & 83.24 & 65.91 & 70.67 \\
Joint + pointing & 3 & 65.1594 & 43.78 & 82.99 & 64.49 & 71.33 \\
Replay 40\% & 1 & 65.1669 & 44.48 & 82.88 & 68.22 & 69.67 \\
Replay 40\% & 2 & 64.6167 & 44.53 & 82.55 & 66.05 & 69.67 \\
Replay 40\% & 3 & 64.4225 & 44.27 & 82.36 & 65.84 & 69.67 \\
Replay 50\% & 1 & 64.8959 & 44.57 & 82.77 & 67.60 & 69.67 \\
Replay 50\% & 2 & 64.7488 & 43.77 & 82.47 & 67.22 & 70.67 \\
Replay 50\% & 3 & 64.1515 & 43.75 & 82.31 & 66.24 & 68.67 \\
Replay 66.67\% & 1 & 65.3648 & 45.05 & 82.94 & 67.98 & 70.33 \\
Replay 66.67\% & 2 & 64.6862 & 44.46 & 82.77 & 66.45 & 71.00 \\
Replay 66.67\% & 3 & 64.5634 & 44.28 & 82.75 & 66.24 & 69.67 \\
\bottomrule
\end{tabularx}
\end{table*}

\begin{table*}[htbp]
\centering\small
\caption{Training budgets for the joint training and replay experiments.}
\label{tab:full-budgets}
\setlength{\tabcolsep}{3.5pt}
\begin{tabularx}{\textwidth}{>{\raggedright\arraybackslash}Xrrrr}
\toprule
Recipe & Batch & LR & Updates & Samples/epoch \\
\midrule
Joint & 64 & 1e-05 & 939 & 20000 \\
Replay 25\% & 32 & 5e-06 & 816 & 8704 \\
Joint + pointing & 64 & 1e-05 & 1413 & 30144 \\
Replay 40\% & 32 & 5e-06 & 1020 & 10880 \\
Replay 50\% & 32 & 5e-06 & 1224 & 13056 \\
Replay 66.67\% & 32 & 5e-06 & 1836 & 19584 \\
\bottomrule
\end{tabularx}
\end{table*}

\FloatBarrier

\section{Parameter-Merging Experiments}\label{sec:parameter_experiments}

\FloatBarrier

\subsection{Merging Endpoints and Implementations}

Parameter merging uses the foundation model $F$ and a pointing-adapted checkpoint $P_{20}$ as endpoints. $P_{20}$ is obtained from the original backbone Q after 20 steps of group relative policy optimization (GRPO)~\cite{shao2024deepseekmath}, using a continuous geometric pointing reward and a KL-divergence penalty against frozen Q with coefficient 0.10. Its 5,120 prompts are equally divided between pointing and preservation; preservation prompts receive zero external reward, and eight responses are sampled per prompt. The endpoints capture parameter changes from broad embodied supervision and early pointing reinforcement learning.

\begin{equation}
W_{\mathrm{linear}}=0.8 W_F+0.2 W_{P_{20}}.
\label{eq:merge-endpoints}
\end{equation}
Full-weight linear interpolation assigns coefficients to $F$ and $P_{20}$ in this order; the other two merging implementations retain nominal weights of 0.8:0.2.

We compare three merging implementations on these endpoints. Full-weight linear interpolation achieves a nine-benchmark mean of 64.1931, Core-TIES achieves 63.9530, and DARE achieves 55.9718. The implementations differ in parameter representation and configuration: linear interpolation operates on full weights; Core-TIES uses core-space merging with density 0.1 and output rank 384; and DARE uses dare\_ties\_svd from the adapter library with density 0.5 and rank 384. The 8.22-point gap between linear interpolation and DARE therefore reflects these complete configurations; isolating the roles of the merging operation, parameter representation, and sparsity settings requires further study.~\cite{yadav2023ties,yu2024language}

\begin{table*}[htbp]
\centering
\caption{\textbf{Parameter-merging recipes and nine-benchmark results.} All three recipes merge the shared embodied foundation $F$ and pointing-adapted checkpoint P\textsubscript{2}\textsubscript{0} with weights of 0.8:0.2, using their respective parameter representations, sparsity densities, and output ranks. Mean9 is the mean over nine benchmarks; differences are relative to Linear~\cite{yadav2023ties,yu2024language}.}
\label{tab:merge_comparison}
\smallskip
\iflatexml\includegraphics[width=\linewidth]{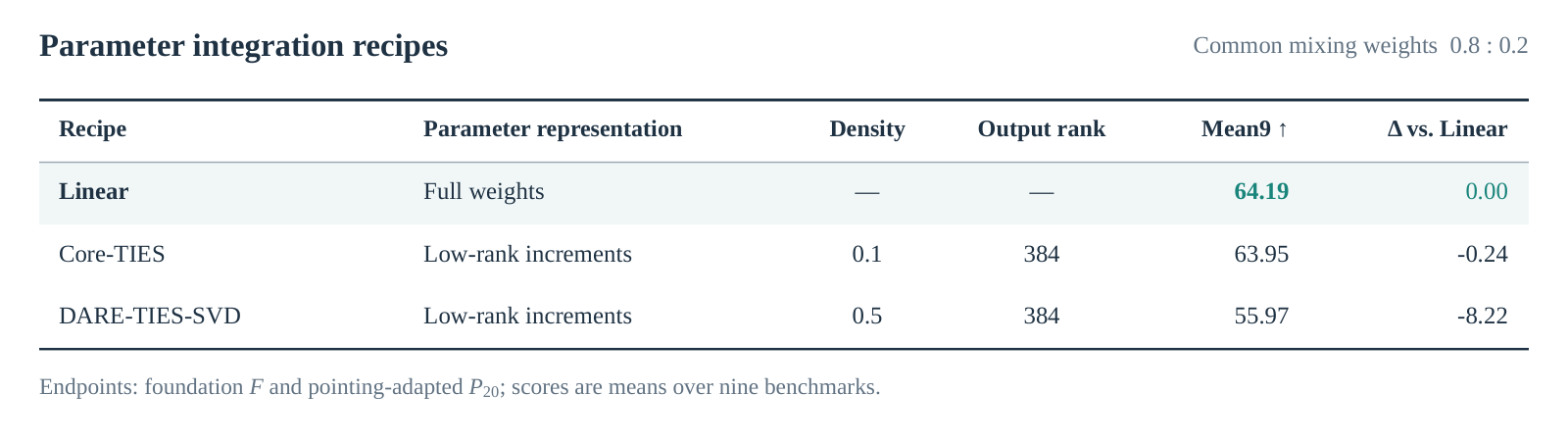}\else\includegraphics[width=\linewidth]{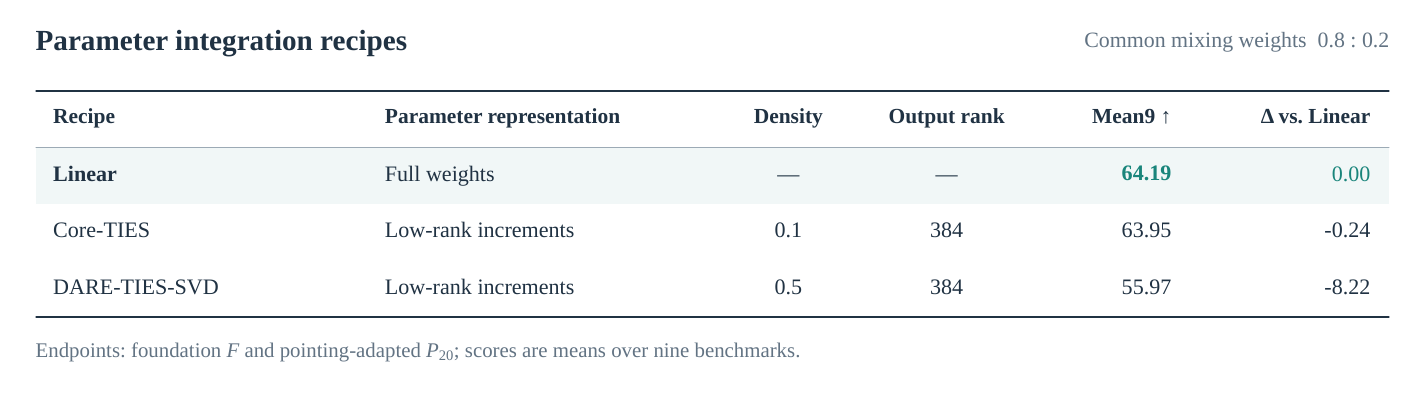}\fi
\end{table*}

Linear interpolation and Core-TIES have similar means but different transfer profiles. Linear interpolation scores 45.80 on UniEQA, above 44.29 for Core-TIES; Core-TIES scores 68.33 on VABench-Point, above 67.00 for linear interpolation, and is also slightly higher on EmbSpatial. The two merges retain strengths on different tasks, showing that similar aggregate scores can correspond to distinct cross-task performance profiles.

\FloatBarrier

\subsection{Foundation Interpolation and Expert Increments}

A second experiment uses $\lambda$ to interpolate language parameters between Q and $F$, then adds the low-rank increment $\Delta E_h$ of a separately trained reasoning adapter, scaled by an independent coefficient $\mu$. This adapter is trained on $F$ for one epoch with 3,821 examples, rank 128, and scaling factor 256, and supplies the expert increment for this experiment. Interpolation and increment application both affect 252 language matrices, allowing separate control over the foundation weights and the reasoning-adaptation update.

\begin{align}
W_\lambda &= (1-\lambda)W_Q+\lambda W_F,\\
\Delta E_h &= (\alpha/r)BA=2BA,\\
W_{0.75,\mu} &= W_{0.75}+\mu\Delta E_h.
\label{eq:merge-coefficients}
\end{align}
$\lambda$ is the weight of foundation $F$; $\mu$ controls the reasoning adapter increment $\Delta E_h$. A and B are the adapter's low-rank matrices.

Scalar coefficient scans provide similar evidence. As $\lambda$ increases from 0.5 to 0.75 and 1.0, VABench-Point scores are 62.67, 70.67, and 70.67, while UniEQA scores are 47.72, 46.35, and 44.32. Adding the expert increment with $\mu$ = 0.75 to the $\lambda$ = 0.75 model improves ERQA by 4.25 points and reduces VABench-Point by 2.67. Module-specific probes using an attention coefficient of 0.35 and feed-forward coefficient of 0.5 improve some question-answering metrics. Together, the complete scalar scans and local probes show that an increment's effect depends on its parameter context.

\FloatBarrier

\subsection{Expert-Weight Scans and Module-Wise Merging}

A separate experiment interpolates between $F+\Delta E_h$ and the pointing-adapted model $P_{20}$, varying the weight $w$ assigned to the former.

\FloatBarrier

\begin{figure*}[htbp]
\centering
\iflatexml\includegraphics[width=\linewidth]{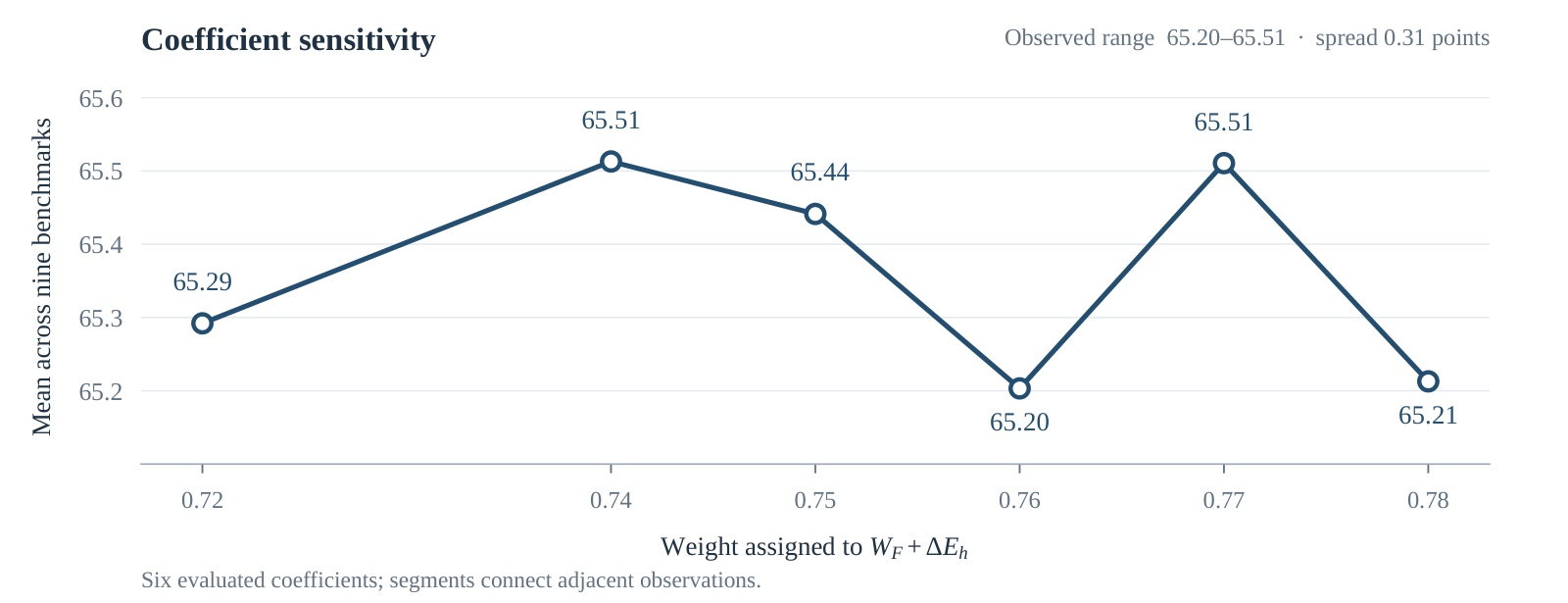}\else\includegraphics[width=\linewidth]{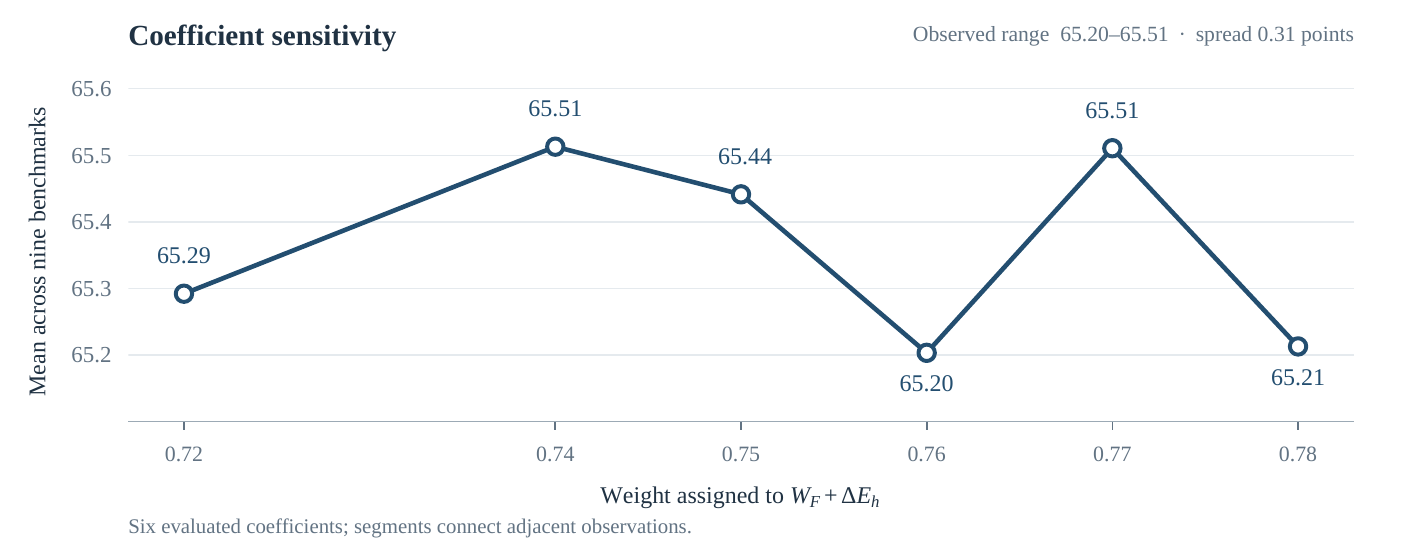}\fi
\caption{\textbf{Nine-benchmark mean across merging coefficients.} Interpolation between $W_F+\Delta E_h$ and $W_{P_{20}}$ is evaluated at six coefficient values: $W(w)=w(W_F+\Delta E_h)+(1-w)W_{P_{20}}$. The horizontal axis $w$ is the weight assigned to $W_F+\Delta E_h$, and segments connect adjacent evaluated settings. The nine-benchmark means range from 65.20 to 65.51, spanning 0.31 points.}
\label{fig:coefficient_scan}
\end{figure*}

\begin{table*}[htbp]
\centering\small
\caption{Module-wise merging relative to uniform coefficient 0.5.}
\label{tab:module-wise}
\setlength{\tabcolsep}{3.5pt}
\begin{tabularx}{\textwidth}{>{\raggedright\arraybackslash}Xrrrr}
\toprule
Module-wise recipe & Mean8 & UniEQA $\Delta$ & ERQA $\Delta$ & Mean8 $\Delta$ \\
\midrule
Attention 0.35 / MLP 0.50 & 64.2217 & +0.8681 & +0.2500 & $-$0.0082 \\
\bottomrule
\end{tabularx}
\end{table*}

Module-wise merging is evaluated on eight tasks, excluding VSIBench. This experiment examines how module-specific merging coefficients affect task performance.

\FloatBarrier

\section{Additional Evidence on ECT and Representation Preservation}\label{sec:supervision_evidence}

\FloatBarrier

\subsection{ECT: Supervision Formats and Distractor Analysis}

Embodied Choice Tuning (ECT) separates candidate information from output targets while sharing visual observations, questions, and correct answers. Letter supplies four candidates and predicts the correct letter; Content retains the candidates and predicts answer text; Joint predicts both letter and text; and Open supplies the image and question and predicts the same answer text. Content and Open consequently compare candidate information with identical target strings, while Letter, Content, and Joint compare supervision targets under shared candidate inputs.

In the three-seed Qwen3.5-4B comparison, the nine-benchmark means for the base model, Letter, Content, Joint, and Open are 53.40, 57.29, 56.13, 56.80, and 55.02. The 1.11-point Content advantage over Open supports the transfer value of candidate context itself; the additional 1.16-point Letter advantage over Content indicates that target design also matters. In paired experiments using the same Qwen seed, replacing confusable distractors with easier distractors reduces Letter, Content, and Joint performance by 1.08, 2.04, and 1.76 points. The intervention changes candidates for 6,098 of the 10,000 questions; the remaining questions share their original candidates. The supervision-format figure summarizes the comparisons across models.

\begin{figure*}[tbp]
\centering
\iflatexml\includegraphics[width=\linewidth]{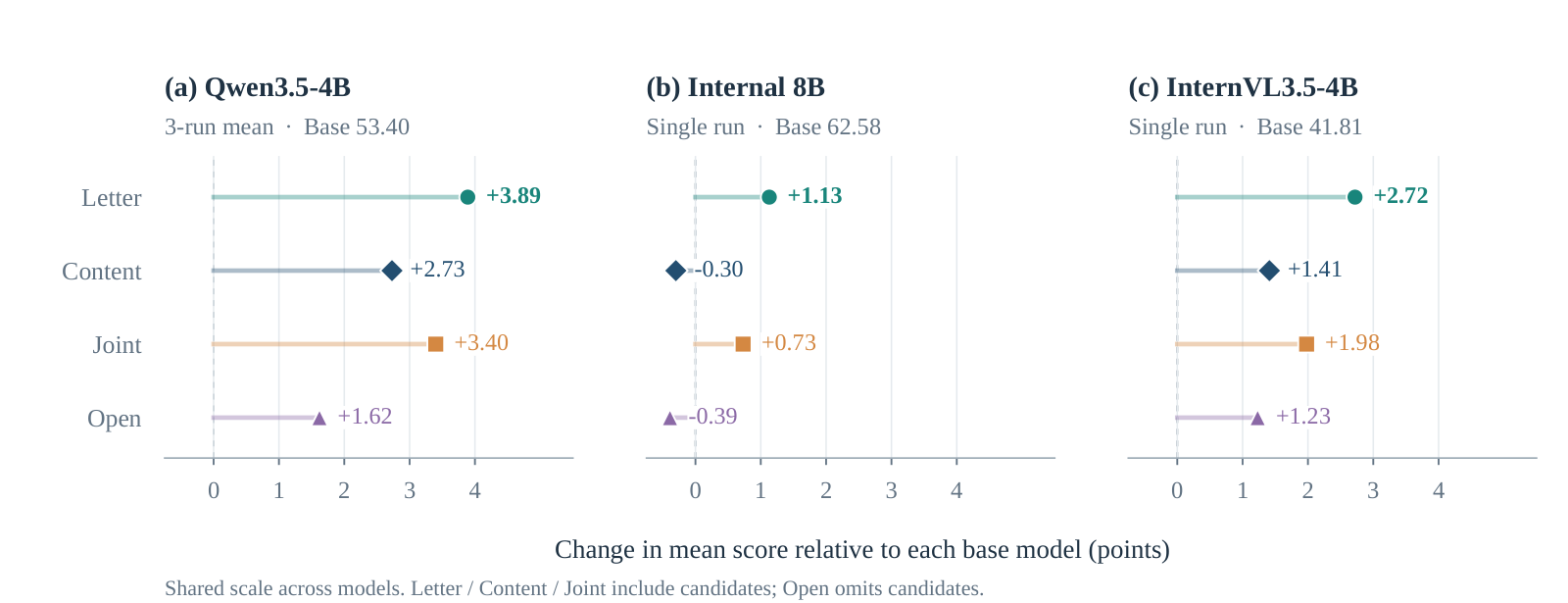}\else\includegraphics[width=\linewidth]{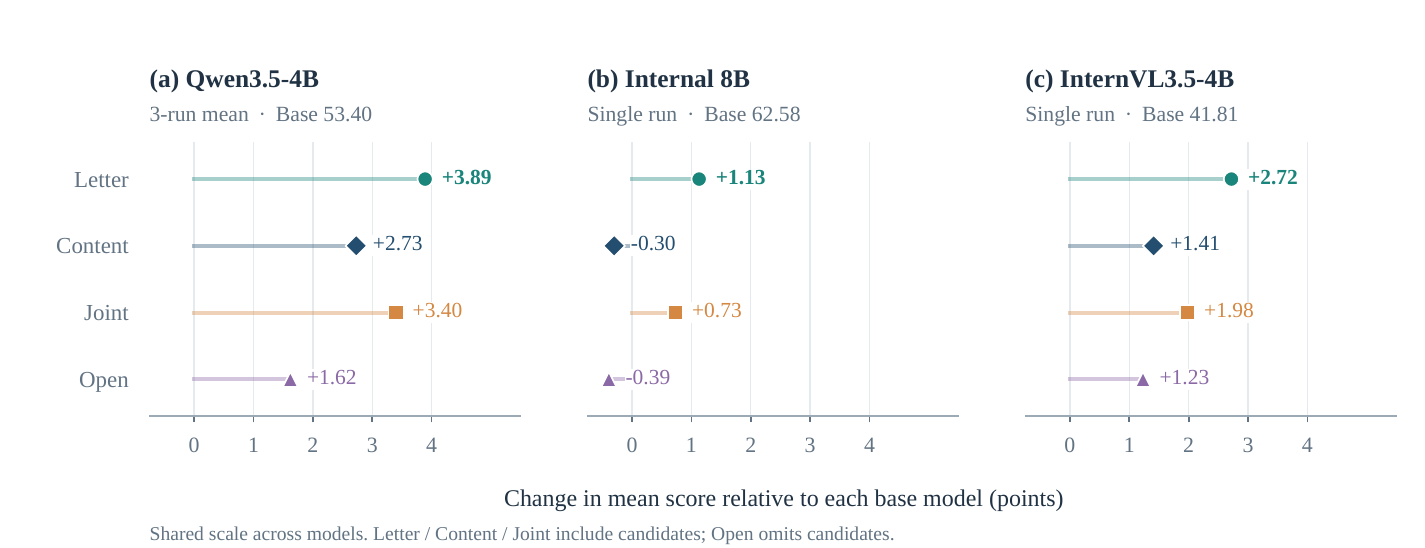}\fi
\par\smallskip
{\setlength{\tabcolsep}{9pt}
\renewcommand{\arraystretch}{1.12}\small
\begin{tabular}{@{}lrrrrr@{}}
\toprule
\textbf{Model} & \textbf{Base} & \textbf{Letter} & \textbf{Content} & \textbf{Joint} & \textbf{Open} \\
\midrule
Qwen3.5-4B & 53.40 & 57.29 & 56.13 & 56.80 & 55.02 \\
Internal 8B & 62.58 & 63.71 & 62.28 & 63.31 & 62.19 \\
InternVL3.5-4B & 41.81 & 44.53 & 43.22 & 43.79 & 43.04 \\
\bottomrule
\end{tabular}
}
\caption{\textbf{Comparisons of supervision formats in ECT.} The three panels share a horizontal scale and show changes in the nine-benchmark mean relative to each base model. The table reports the absolute scores of the base models and all four supervision formats. Qwen3.5-4B reports the mean of three training runs; the other models use single runs. Letter, Content, and Joint retain candidates and supervise a letter, answer text, or both; Open removes candidates and supervises answer text.}
\label{fig:ect_formats}
\end{figure*}

Single-seed extensions examine additional models: Letter and Open score 63.71 and 62.19 for the Internal 8B model, and 44.53 and 43.04 for InternVL3.5-4B. The advantage of letter supervision is therefore also observed in these models, while evaluation retains native multiple-choice, open-answer, or coordinate interfaces. This supports transfer across test interfaces and provides methodological evidence for the embodied multiple-choice initialization used to construct Scorpis.

These results are consistent with a discriminative-learning interpretation: candidate sets place visual evidence and semantically similar answers in a shared context, requiring the model to identify distinguishing information. Short letter targets also change the distribution of supervision lengths. Letter averages two tokens, compared with 8.76 for Content/Open; the longest 10\% of the latter examples account for 32.44\% of supervised tokens. Token-averaged losses consequently weight examples differently. Candidate semantics, target content, and length jointly offer plausible explanations, with the length effect requiring independent control for causal attribution.

\par\medskip\noindent\begin{minipage}{\columnwidth}
\centering\normalsize
\captionof{table}{ECT distractor comparison. Qwen3.5-4B, seed 42. Questions and correct answers are held fixed while distractor semantics change; values are nine-benchmark means.}
\label{tab:ect-distractors}
\setlength{\tabcolsep}{3.5pt}
\begin{tabularx}{\columnwidth}{>{\raggedright\arraybackslash}X>{\raggedright\arraybackslash}X>{\raggedright\arraybackslash}X>{\raggedright\arraybackslash}X}
\toprule
ECT target & Confusable & Mismatched & Difference \\
\midrule
Letter & 57.23 & 56.15 & +1.08 \\
Content & 56.72 & 54.68 & +2.04 \\
Joint & 56.71 & 54.95 & +1.76 \\
\bottomrule
\end{tabularx}
\end{minipage}\par\medskip

\FloatBarrier

\subsection{ReTAP: Representation Preservation in Continual Text Learning}

Representation-based Task Anchoring and Preservation (ReTAP) studies retention of previously learned tasks in continual text instruction tuning. Alongside supervision on the current task, training samples historical prompt anchors, generates responses with the current student, and uses hidden representations from frozen teachers on the same sequences as matching targets. For each previously learned task, the teacher is selected from completed checkpoints using an independent validation set; representation loss is normalized over response token positions, supervised layers, and hidden dimensions. The following experiments use Qwen2.5-7B-Instruct~\cite{qwen2025qwen25technicalreport} on the eight-task TRACE sequence~\cite{wang2023trace}. Final average measures task performance after all training stages, while backward transfer (BWT)~\cite{lopez2017gradient} measures changes on earlier tasks relative to when they were first learned; negative values indicate forgetting.

In the single-seed comparison on an eight-task text sequence with Qwen2.5-7B-Instruct, both objectives use the same procedures for student sampling and selection of teacher checkpoints. Representation mean-squared error achieves a final average of 66.66 and backward transfer of $-$0.21; the best tested reverse-KL configuration reaches 64.01 and $-$2.61. The respective advantages are 2.65 and 2.40 points. Varying the preservation loss weight also reveals a trade-off: a weight of 5 gives the highest average, whereas a weight of 20 gives the highest backward transfer. The effect of representation supervision therefore depends on the preservation loss weight and the final metric of interest.

\par\medskip\noindent\begin{minipage}{\textwidth}\centering
\captionof{table}{\textbf{Supervision using representations or output distributions in ReTAP.} Qwen2.5-7B-Instruct, eight TRACE text tasks, original order, one training run; K=8 and historical-prompt ratio 0.01. The KL row is the best of five tested weights.}
\label{tab:retap_ablation}
\smallskip
{\setlength{\tabcolsep}{3pt}
\renewcommand{\arraystretch}{1.12}\footnotesize
\begin{tabularx}{\linewidth}{@{}>{\raggedright\arraybackslash}X rrr@{}}
\toprule
\textbf{Objective} & \textbf{\makecell{Preservation\\weight}} & \textbf{Average} & \textbf{\makecell{Backward\\transfer}} \\
\midrule
Reverse KL & 10 & 64.01 & -2.61 \\
Raw representation MSE & 10 & 66.66 & -0.21 \\
\bottomrule
\end{tabularx}
}
\end{minipage}\par\medskip

\par\medskip\noindent\begin{minipage}{\columnwidth}
\centering\normalsize
\captionof{table}{ReTAP supervised-layer comparison. Qwen2.5-7B-Instruct, eight text tasks, one training run. The comparison examines the influence of supervised layers on continual-learning performance.}
\label{tab:retap-layers}
\setlength{\tabcolsep}{3.5pt}
\begin{tabularx}{\columnwidth}{>{\raggedright\arraybackslash}X>{\raggedright\arraybackslash}X>{\raggedright\arraybackslash}X}
\toprule
Supervised layers & Avg & BWT \\
\midrule
First & 60.13 & $-$6.94 \\
Middle & 59.27 & $-$7.42 \\
Last & 65.84 & $-$0.46 \\
Last four & 66.48 & $-$1.08 \\
All & 66.66 & $-$0.21 \\
\bottomrule
\end{tabularx}
\end{minipage}\par\medskip

\FloatBarrier

\section{Training Configurations and Data Details}\label{sec:construction_data}

\FloatBarrier

\subsection{Training Configurations and Implementation Details}

\begin{table*}[htbp]
\centering\normalsize
\caption{Main training configurations across stages}
\label{tab:training_stages}
\setlength{\tabcolsep}{3.5pt}
\begin{tabularx}{\textwidth}{>{\raggedright\arraybackslash}X>{\raggedright\arraybackslash}X>{\raggedright\arraybackslash}X>{\raggedright\arraybackslash}X>{\raggedright\arraybackslash}X}
\toprule
Configuration & Foundation SFT & Reasoning expert & Scene expert & MOPRD \\
\midrule
Training records & 1,048,679 & 10,000 & 5,700 & 3,915 \\
LoRA rank / alpha & 384 / 768 & 384 / 768 & 128 / 256 & 384 / 768 \\
LoRA dropout & 0.05 & 0.05 & 0.05 & 0.05 \\
Learning rate & $10^{-4}$ & $10^{-5}$ & $10^{-5}$ & $10^{-5}$ \\
LR schedule & Cosine & Constant & Constant & Constant \\
Warmup & 5\% & 10 updates & 6 updates & 0 \\
Weight decay & 0.1 & 0.01 & 0.01 & 0.01 \\
Global batch per update & 16 packed sequences & 32 examples & 32 examples & 16 prompts, 2 responses each \\
Maximum length (tokens) & 32,768 (sequence) & 32,768 (sequence) & 16,384 (sequence) & 16,384 prompt + up to 64 response \\
Training duration & 2 epochs & 3 epochs & 1 epoch & 80 rollout iterations \\
Optimizer updates & 8,514 & 939 & 179 & 4 minibatches per iteration \\
Number of GPUs & 8 & 4 & 4 & 4 \\
\bottomrule
\end{tabularx}
\end{table*}

\begin{table*}[htbp]
\centering\normalsize
\caption{Generation and representation-supervision settings for MOPRD}
\label{tab:moprd_settings}
\setlength{\tabcolsep}{3.5pt}
\begin{tabularx}{\textwidth}{>{\raggedright\arraybackslash}X>{\raggedright\arraybackslash}X}
\toprule
Configuration & Setting \\
\midrule
Prompts per rollout iteration & 64 \\
Responses per prompt & 2 \\
Sampling temperature & 1.0 \\
Maximum response length & 64 tokens \\
Supervised positions & Valid response positions \\
Number of supervised layers & 36 \\
Hidden dimension & 4,096 \\
Domain loss weights & 0.5 / 0.5 \\
Optimizer & AdamW~\cite{loshchilov2019decoupledweightdecayregularization} \\
Frames per scene input & ScanNet: 64; HM3D: 32 \\
Maximum pixels per image & 196,608 \\
\bottomrule
\end{tabularx}
\end{table*}

Update counts for the three supervised-training stages refer to optimizer parameter updates. MOPRD is counted in rollout iterations: each iteration generates two responses for each of 64 prompts and divides them into four optimizer minibatches, so 80 rollout iterations correspond to 320 parameter updates.

Domain-wise representation losses are normalized by valid response positions across the complete optimizer batch, consistently accounting for distributed execution and gradient accumulation. If an optimizer batch contains only one domain, loss weights are renormalized over the domain that is present. The student uses mixed-precision computation, while teachers provide representation targets in FP32.

An additional 412 internal validation examples are used to monitor the reasoning expert's validation loss after each epoch. After MOPRD, the student's LoRA weights are merged into the corresponding backbone, and the complete model is exported in FP32 for standalone inference.

\FloatBarrier

\subsection{Data Composition and Construction Details}

\begin{table*}[htbp]
\centering
\caption{\textbf{Data composition and supervision across training stages.} Foundation supervision contains 1,048,679 records, and choice-based embodied reasoning supervision contains 10,000 records. Scene-QA supervision uses 5,700 training and 300 validation examples. The multi-teacher stage uses 1,915 mixed embodied prompts and 2,000 scene prompts, with supervision supplied by teacher hidden states at response positions.}
\label{tab:data_composition}
\smallskip
\iflatexml\includegraphics[width=\linewidth]{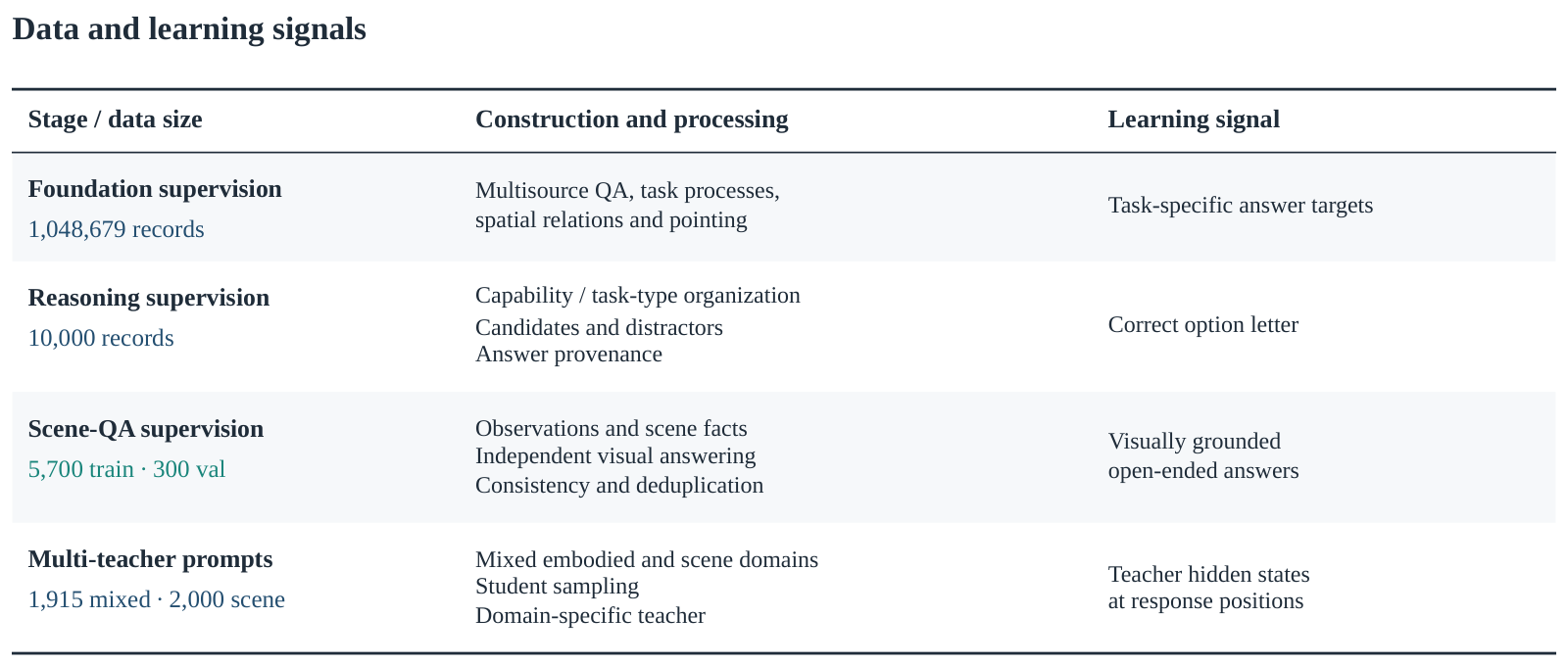}\else\includegraphics[width=\linewidth]{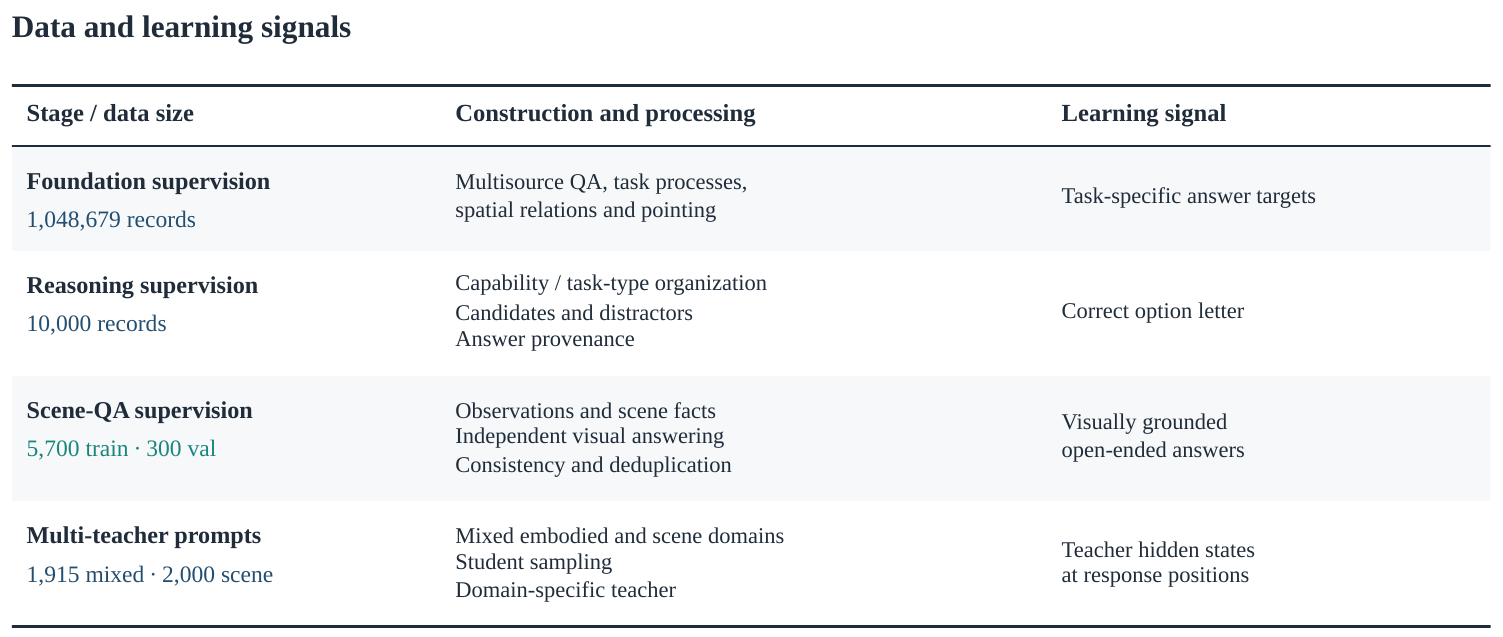}\fi
\end{table*}

\begin{figure*}[htbp]
\centering
\iflatexml\includegraphics[width=\linewidth]{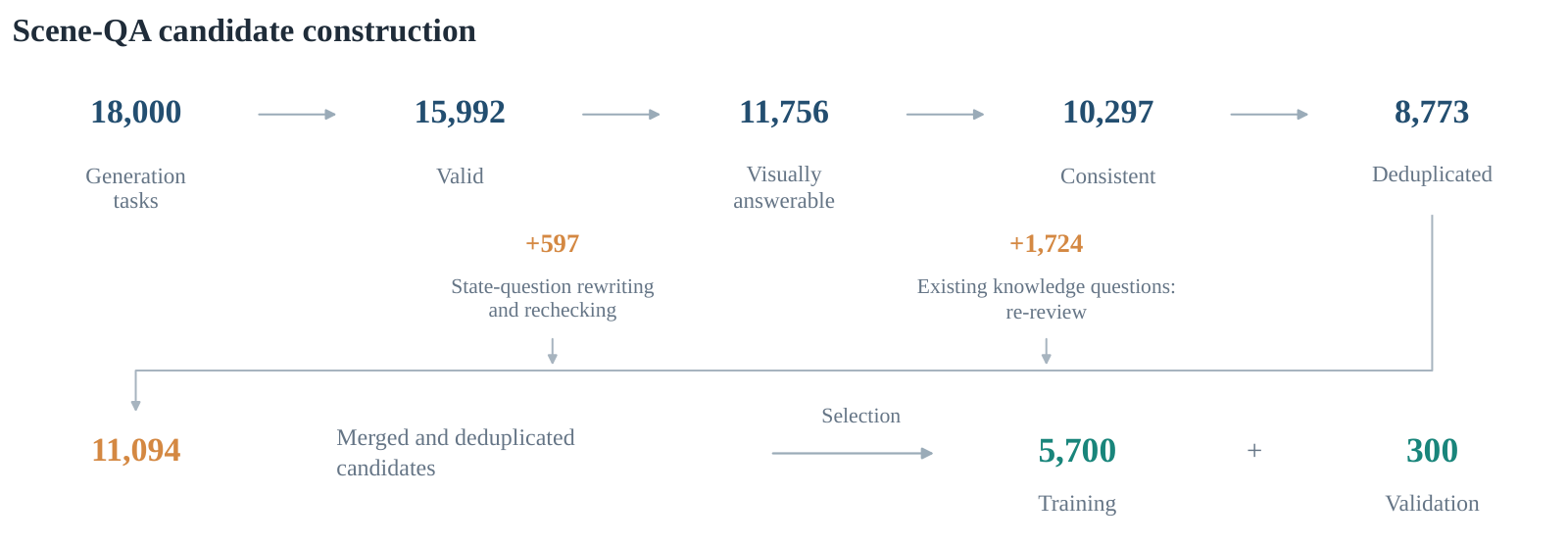}\else\includegraphics[width=\linewidth]{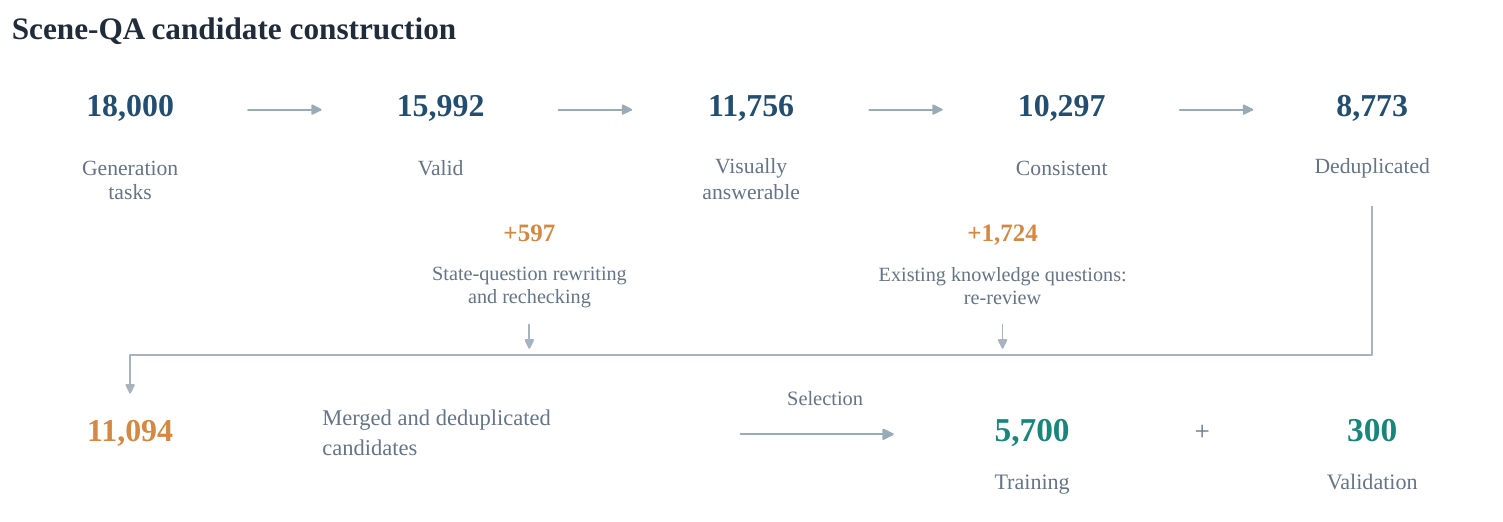}\fi
\caption{\textbf{Scene-QA candidate construction and selection.} Starting from 18,000 generation tasks, validity, independent visual-answerability, consistency, and deduplication checks retain 15,992, 11,756, 10,297, and 8,773 candidates, respectively. State-question rewriting and rechecking add 597 candidates, and re-review of existing environmental-knowledge questions adds 1,724. Merging and deduplication yield 11,094 candidates, from which we select 5,700 training and 300 validation examples to balance task and scene coverage.}
\label{fig:data_pipeline}
\end{figure*}

Shared foundation training reads nine logical input files. These are loading and selection units rather than nine distinct datasets; the multisource aggregate itself contains several upstream sources. Table~\ref{tab:foundation_data_composition} reports selected record counts before preprocessing. The modality descriptions follow the available training input files; videos are converted into sampled frames during model processing.

Spatial and grounding supervision draws on sources including RefSpatial~\cite{zhou2026roborefer}, RoboPoint~\cite{yuan2024robopoint}, PRISM, PixMo point annotations~\cite{deitke2025molmo}, VLM-3R~\cite{fan2026vlm}, and EmbSpatial~\cite{du2024embspatial}. Action and temporal supervision includes RoboVQA~\cite{sermanet2024robovqa}, ALFRED~\cite{shridhar2020alfred}, and activity data from HoloAssist~\cite{wang2023holoassist}, BridgeV2~\cite{walke2023bridgedata}, and AgiBot~\cite{world2025agibot}. General multimodal supervision also covers image question answering, text recognition, document understanding, and chart understanding.

\begin{table*}[htbp]
\centering\normalsize
\caption{Logical Input Composition of Shared Foundation Training. Counts denote records selected by the training configuration before preprocessing. The two ALFRED inputs select 6,357 and 7,248 records from files containing 12,714 and 14,495 records, respectively; the other seven logical inputs use their full files. Modalities describe the converted training inputs rather than the complete modality coverage of the original datasets.}
\label{tab:foundation_data_composition}
\setlength{\tabcolsep}{3.5pt}
\begin{tabularx}{\textwidth}{>{\raggedright\arraybackslash}X>{\raggedright\arraybackslash}X>{\raggedright\arraybackslash}X}
\toprule
Logical input & Selected records & Input modalities \\
\midrule
Multisource aggregate & 898,703 & Multisource mixture, including images and videos \\
EA-Temporal / ALFRED type 1 & 6,357 & Multiple images \\
EA-Temporal / ALFRED type 2 & 7,248 & Multiple images \\
VSI-590K & 45,888 & Single images and videos \\
VLM-3R & 33,067 & Video \\
EmbSpatial & 7,403 & Single images \\
HoloAssist & 16,959 & Video \\
BridgeV2 & 19,046 & Video \\
AgiBot & 19,122 & Video \\
Total & 1,053,793 & Mixed modalities \\
\bottomrule
\end{tabularx}
\end{table*}

Preprocessing retains 1,048,679 of the 1,053,793 selected records, which are then packed into 68,118 training sequences. Some records contain multiple question-answer turns, so records, question-answer turns, and packed sequences use different counting units. Complete filtering reasons for the 5,114 excluded records are unavailable, and the original run did not retain per-file checksums, limiting exact reproduction of the filtering process and verification of the input data version.

\FloatBarrier

\subsection{Embodied Reasoning Data Construction}

The embodied reasoning corpus contains 10,000 questions from 19 data sources, spanning eight capability groups: action, state, task, spatial, multi-view, pointing, trajectory, and other visual reasoning. Each question contains four distinct options and one correct answer, with correct positions balanced across A, B, C, and D.

The dataset is constructed through three routes. We adapt 2,879 released multiple-choice questions, retaining the original question, correct answer, and three original distractors. Another 3,740 questions are constructed from structured annotations, with answers determined from information such as counts, trajectories, instances, camera poses, depth, or map topology. The remaining 3,381 questions are generated by a model conditioned on images or ordered frames, a specified question type, and necessary task conditions. Distractors preserve the answer domain of the question: count questions use nearby valid quantities, while pointing and multi-view questions use alternative marked points, directions, or relations. For model-generated questions, a separate request with the reference answer hidden checks visual support, answer uniqueness, and alignment with the intended capability. Screening across the construction routes additionally draws on source-label validation, deterministic computation checks, format and label-binding checks, and model-assisted semantic review. These checks do not constitute independent human relabeling of the entire corpus.

\FloatBarrier

\subsection{Scene Question-Answering Data Construction}

The scene question-answering data cover seven capabilities---object localization, object recognition, state recognition, attribute recognition, spatial understanding, functional reasoning, and environmental common sense---further divided into 23 subtypes. Questions concern object identity, location, and state, as well as relationships between objects and their task-related uses.

We construct sequences of scene observations from ScanNet and HM3D~\cite{dai2017scannet,ramakrishnan2021habitat}. For ScanNet, we uniformly sample 64 frames along the original scan sequence. For HM3D, we sample camera poses at equal distances along navigable paths and render 32 frames in traversal order. Training retains all frames in each sequence, allowing the model to locate question-relevant objects, states, and spatial cues across observations and combine information from multiple views when needed. This input organization provides training conditions for evidence retrieval within scene contexts and information integration across observations.

Question-answer construction combines visual observations with structured facts. We sample 16 or 32 frames from the scene context and use Qwen3.8-Max to generate questions and reference answers based on the visual observations and structured facts. Qwen3.7-Plus then answers independently using only the images and the new question, without access to the generator's answer or structured facts. A separate request checks semantic agreement between the answers, alongside automatic screening for format, confidence, and evidence mode. Starting from 18,000 generation tasks, filtering, question deduplication, state-question repair, and re-review of environmental common-sense questions produce a candidate pool of 11,094 question-answer pairs.

We select 6,000 scene question-answering examples from 11,094 candidates, aiming to balance coverage across task types and scenes as evenly as possible.

Scene question-answering training and internal validation are split by scene group, with repeated scans of the same ScanNet scene assigned to one group. The final 5,700 training examples cover 596 scene groups, and the 300 validation examples cover 31 scene groups, with no groups shared between these two splits. The scene teacher checkpoint is selected based on validation-set performance.

\FloatBarrier

\subsection{Multi-Teacher Training Prompts}

The 3,915 MOPRD prompts comprise 1,915 mixed embodied questions and 2,000 scene questions. The mixed questions include 483 from VSI/ScanNet, 173 from EPIC, 508 from EgoPlan~\cite{chen2026egoplan}, 687 from ALFRED, and 64 from EgoTaskQA/LEMMA~\cite{jia2022egotaskqa,jia2020lemma}. Scene questions are selected from the scene expert's 5,700 training examples through sampling stratified by data source and capability, with preference for less frequently sampled scenes and contexts. We check the question text, images, and sampled video frames, then validate each complete example with the training processor.

\FloatBarrier

\clearpage

\raggedbottom

\section{Complete Embodied-Arena Evaluation Results}\label{sec:full_leaderboard}

\par\medskip\noindent\begin{minipage}{\textwidth}\centering
\captionof{table}{\textbf{Embodied Capability Evaluation: complete results.} Seven core capability scores and the average score for 20 models, ordered by average score. Dashes indicate unavailable results.}
\label{tab:public_capabilities_full}
\smallskip
{\setlength{\tabcolsep}{2.5pt}%
\renewcommand{\arraystretch}{1.12}%
\fontsize{8}{9.4}\selectfont%
\begin{tabularx}{6.875in}{@{}r>{\raggedright\arraybackslash}Xrrrrrrrr@{}}
\toprule
{\fontsize{7.2}{8.2}\selectfont\bfseries\makecell[r]{\#}} & {\fontsize{7.2}{8.2}\selectfont\bfseries\makecell[l]{Model}} & {\fontsize{7.2}{8.2}\selectfont\bfseries\makecell[r]{Avg\\Score}} & {\fontsize{7.2}{8.2}\selectfont\bfseries\makecell[r]{Object\\Perception}} & {\fontsize{7.2}{8.2}\selectfont\bfseries\makecell[r]{Spatial\\Perception}} & {\fontsize{7.2}{8.2}\selectfont\bfseries\makecell[r]{Temporal\\Perception}} & {\fontsize{7.2}{8.2}\selectfont\bfseries\makecell[r]{Embodied\\Knowledge}} & {\fontsize{7.2}{8.2}\selectfont\bfseries\makecell[r]{Embodied\\Reasoning}} & {\fontsize{7.2}{8.2}\selectfont\bfseries\makecell[r]{Embodied\\Navigation}} & {\fontsize{7.2}{8.2}\selectfont\bfseries\makecell[r]{Embodied\\Task\\Planning}} \\
\midrule
1 & \textbf{Scorpis (Ours)}\newline{\fontsize{6.5}{7.5}\selectfont 2026} & \textbf{60.89} & 64.03 & 69.22 & 56.43 & 69.91 & 54.24 & 49.91 & 62.52 \\
2 & ABot-ER-Preview\newline{\fontsize{6.5}{7.5}\selectfont 2026\enspace\textbar{}\enspace{}AMAP, Alibaba} & 58.95 & 65.35 & 67.27 & 50.59 & 67.79 & 57.00 & 42.98 & 61.71 \\
3 & Wall-Brain-Preview\newline{\fontsize{6.5}{7.5}\selectfont 2026\enspace\textbar{}\enspace{}X Square Robot} & 56.96 & 62.55 & 69.28 & 45.47 & 65.11 & 50.49 & 49.83 & 55.97 \\
4 & RynnBrain-8B\newline{\fontsize{6.5}{7.5}\selectfont 2026\enspace\textbar{}\enspace{}Alibaba-DAMO-Academy} & 55.24 & 64.56 & 70.24 & 50.99 & 52.79 & 51.99 & 45.43 & 50.67 \\
5 & KnowinBrain\newline{\fontsize{6.5}{7.5}\selectfont 2025\enspace\textbar{}\enspace{}KNOWIN} & 55.15 & 61.93 & 65.89 & 54.36 & 60.84 & 52.90 & 37.57 & 52.59 \\
6 & Embodied-R1.5\newline{\fontsize{6.5}{7.5}\selectfont 2025\enspace\textbar{}\enspace{}Tianjin University} & 54.17 & 59.24 & 59.67 & 43.95 & 63.87 & 50.95 & 40.61 & 60.92 \\
7 & IflyBot-VLM-8B\newline{\fontsize{6.5}{7.5}\selectfont 2025\enspace\textbar{}\enspace{}iFlyTek} & 40.06 & 36.35 & 51.81 & 30.20 & 42.42 & 45.43 & 28.60 & 45.60 \\
8 & Space-R\newline{\fontsize{6.5}{7.5}\selectfont 2025\enspace\textbar{}\enspace{}Peking University} & 39.46 & 48.94 & 40.34 & 34.00 & 48.66 & 28.57 & 42.58 & 33.16 \\
9 & RoboBrain2.0-32B\newline{\fontsize{6.5}{7.5}\selectfont 2025\enspace\textbar{}\enspace{}BAAI} & 39.04 & 39.46 & 36.29 & 37.73 & 57.68 & 26.94 & 40.97 & 34.22 \\
10 & RoboBrain2.0-7B\newline{\fontsize{6.5}{7.5}\selectfont 2025\enspace\textbar{}\enspace{}BAAI} & 37.04 & 44.79 & 35.72 & 28.98 & 47.08 & 29.66 & 34.41 & 38.63 \\
11 & VeBrain\newline{\fontsize{6.5}{7.5}\selectfont 2025\enspace\textbar{}\enspace{}Shanghai AI Lab} & 35.58 & 49.09 & 35.35 & 30.15 & 38.31 & 30.90 & 35.41 & 29.83 \\
12 & Cosmos-Reason-1-7B\newline{\fontsize{6.5}{7.5}\selectfont 2025\enspace\textbar{}\enspace{}NVIDIA} & 35.41 & 41.80 & 34.09 & 33.07 & 45.69 & 26.79 & 33.21 & 33.23 \\
13 & Embodied-R1-3B\newline{\fontsize{6.5}{7.5}\selectfont 2025\enspace\textbar{}\enspace{}Tianjin University} & 33.92 & 36.71 & 33.19 & 30.43 & 56.78 & 25.59 & 28.56 & 26.20 \\
14 & wall-oss-fast\newline{\fontsize{6.5}{7.5}\selectfont 2025\enspace\textbar{}\enspace{}X square robot} & 23.38 & 26.36 & 26.72 & 21.67 & 28.83 & 25.15 & 34.76 & 0.20 \\
15 & Magma\newline{\fontsize{6.5}{7.5}\selectfont 2025\enspace\textbar{}\enspace{}Microsoft} & 20.81 & 25.61 & 25.70 & 17.40 & 24.78 & 17.71 & 23.62 & 10.87 \\
16 & SpatialVLM\newline{\fontsize{6.5}{7.5}\selectfont 2024\enspace\textbar{}\enspace{}Google DeepMind} & 15.71 & 20.72 & 7.04 & 22.32 & 20.42 & 20.10 & 14.10 & 5.30 \\
\textemdash{} & PelicanVL-7B\newline{\fontsize{6.5}{7.5}\selectfont 2025\enspace\textbar{}\enspace{}X-Humanoid} & \textemdash{} & \textemdash{} & \textemdash{} & \textemdash{} & \textemdash{} & \textemdash{} & \textemdash{} & \textemdash{} \\
\textemdash{} & Cambrian-S-7B\newline{\fontsize{6.5}{7.5}\selectfont 2025\enspace\textbar{}\enspace{}NYU \& Stanford} & \textemdash{} & \textemdash{} & \textemdash{} & \textemdash{} & \textemdash{} & \textemdash{} & \textemdash{} & \textemdash{} \\
\textemdash{} & Mimo-Embodied-7B\newline{\fontsize{6.5}{7.5}\selectfont 2025\enspace\textbar{}\enspace{}Xiaomi MiMo} & \textemdash{} & \textemdash{} & \textemdash{} & \textemdash{} & \textemdash{} & \textemdash{} & \textemdash{} & \textemdash{} \\
\textemdash{} & EmbodiedBrain-7B\newline{\fontsize{6.5}{7.5}\selectfont 2025\enspace\textbar{}\enspace{}ZTE} & \textemdash{} & \textemdash{} & \textemdash{} & \textemdash{} & \textemdash{} & \textemdash{} & \textemdash{} & \textemdash{} \\
\bottomrule
\end{tabularx}%
}
\end{minipage}\par\medskip

\FloatBarrier

\par\medskip\noindent\begin{minipage}{\textwidth}\centering
\captionof{table}{\textbf{2D-Embodied QA Benchmarks: complete results.} Nine benchmark scores and the average score for 20 models, ordered by average score. Dashes indicate unavailable results.}
\label{tab:public_benchmarks_full}
\smallskip
{\setlength{\tabcolsep}{2.5pt}%
\renewcommand{\arraystretch}{1.12}%
\fontsize{8}{9.4}\selectfont%
\begin{tabularx}{6.875in}{@{}r>{\raggedright\arraybackslash}Xrrrrrrrrrr@{}}
\toprule
{\fontsize{7.2}{8.2}\selectfont\bfseries\makecell[r]{\#}} & {\fontsize{7.2}{8.2}\selectfont\bfseries\makecell[l]{Model}} & {\fontsize{7.2}{8.2}\selectfont\bfseries\makecell[r]{Avg\\Score}} & {\fontsize{7.2}{8.2}\selectfont\bfseries\makecell[r]{UniEQA}} & {\fontsize{7.2}{8.2}\selectfont\bfseries\makecell[r]{OpenEQA}} & {\fontsize{7.2}{8.2}\selectfont\bfseries\makecell[r]{VSI}} & {\fontsize{7.2}{8.2}\selectfont\bfseries\makecell[r]{ERQA}} & {\fontsize{7.2}{8.2}\selectfont\bfseries\makecell[r]{RoboVQA}} & {\fontsize{7.2}{8.2}\selectfont\bfseries\makecell[r]{Where2\\Place}} & {\fontsize{7.2}{8.2}\selectfont\bfseries\makecell[r]{EmbSpatial}} & {\fontsize{7.2}{8.2}\selectfont\bfseries\makecell[r]{Cosmos}} & {\fontsize{7.2}{8.2}\selectfont\bfseries\makecell[r]{VABench-\\Point}} \\
\midrule
1 & \textbf{Scorpis (Ours)}\newline{\fontsize{6.5}{7.5}\selectfont 2026} & \textbf{66.42} & 52.28 & 63.27 & 64.22 & 46.80 & 71.41 & 77.86 & 83.68 & 68.62 & 69.67 \\
2 & ABot-ER-Preview\newline{\fontsize{6.5}{7.5}\selectfont 2026\enspace\textbar{}\enspace{}AMAP, Alibaba} & 65.14 & 51.68 & 67.91 & 59.85 & 44.35 & 73.74 & 76.11 & 83.85 & 65.96 & 62.79 \\
3 & Wall-Brain-Preview\newline{\fontsize{6.5}{7.5}\selectfont 2026\enspace\textbar{}\enspace{}X Square Robot} & 64.03 & 42.32 & 62.26 & 68.62 & 45.37 & 66.74 & 78.57 & 80.99 & 61.11 & 70.33 \\
4 & Embodied-R1.5\newline{\fontsize{6.5}{7.5}\selectfont 2025\enspace\textbar{}\enspace{}Tianjin University} & 63.33 & 40.90 & 62.96 & 55.09 & 44.50 & 70.13 & 77.00 & 76.43 & 68.63 & 74.33 \\
5 & KnowinBrain\newline{\fontsize{6.5}{7.5}\selectfont 2025\enspace\textbar{}\enspace{}KNOWIN} & 61.31 & 47.01 & 56.05 & 67.69 & 41.00 & 63.01 & 73.00 & 79.78 & 52.94 & 71.33 \\
6 & RynnBrain-8B\newline{\fontsize{6.5}{7.5}\selectfont 2026\enspace\textbar{}\enspace{}Alibaba-DAMO-Academy} & 55.53 & 49.68 & 57.06 & 67.55 & 40.40 & 64.31 & 75.48 & 81.46 & 54.84 & 9.00 \\
7 & Mimo-Embodied-7B\newline{\fontsize{6.5}{7.5}\selectfont 2025\enspace\textbar{}\enspace{}Xiaomi MiMo} & 55.29 & 43.93 & 65.85 & 43.86 & 39.50 & 66.09 & 63.60 & 77.59 & 50.27 & 46.90 \\
8 & IflyBot-VLM-8B\newline{\fontsize{6.5}{7.5}\selectfont 2025\enspace\textbar{}\enspace{}iFlyTek} & 52.10 & 40.63 & 52.95 & 30.47 & 38.38 & 53.60 & 70.76 & 75.05 & 54.95 & \textemdash{} \\
9 & PelicanVL-7B\newline{\fontsize{6.5}{7.5}\selectfont 2025\enspace\textbar{}\enspace{}X-Humanoid} & 49.62 & 45.77 & 57.26 & 53.21 & 37.89 & 65.00 & 57.80 & 72.38 & 42.79 & 14.50 \\
10 & EmbodiedBrain-7B\newline{\fontsize{6.5}{7.5}\selectfont 2025\enspace\textbar{}\enspace{}ZTE} & 48.10 & 39.02 & 51.79 & 37.05 & 38.27 & 63.19 & 34.45 & 74.37 & 46.68 & \textemdash{} \\
11 & RoboBrain2.0-32B\newline{\fontsize{6.5}{7.5}\selectfont 2025\enspace\textbar{}\enspace{}BAAI} & 45.66 & 36.20 & 27.14 & 42.69 & 45.07 & 57.75 & 73.59 & \textemdash{} & \textemdash{} & 37.15 \\
12 & Cambrian-S-7B\newline{\fontsize{6.5}{7.5}\selectfont 2025\enspace\textbar{}\enspace{}NYU \& Stanford} & 44.72 & 43.50 & 53.19 & 63.39 & 35.23 & 37.77 & 10.94 & 69.13 & 44.61 & \textemdash{} \\
13 & Embodied-R1-3B\newline{\fontsize{6.5}{7.5}\selectfont 2025\enspace\textbar{}\enspace{}Tianjin University} & 41.78 & 38.14 & 34.51 & 26.56 & 35.24 & 22.51 & 69.50 & \textemdash{} & \textemdash{} & 66.00 \\
14 & RoboBrain2.0-7B\newline{\fontsize{6.5}{7.5}\selectfont 2025\enspace\textbar{}\enspace{}BAAI} & 40.32 & 33.78 & 24.15 & 36.10 & 33.83 & 57.50 & 62.34 & 67.99 & 40.20 & 7.00 \\
15 & Cosmos-Reason-1-7B\newline{\fontsize{6.5}{7.5}\selectfont 2025\enspace\textbar{}\enspace{}NVIDIA} & 35.85 & 38.38 & 35.17 & 27.41 & 40.28 & 53.75 & 5.21 & 66.96 & 51.13 & 4.33 \\
16 & Space-R\newline{\fontsize{6.5}{7.5}\selectfont 2025\enspace\textbar{}\enspace{}Peking University} & 35.21 & 41.36 & 39.38 & 41.76 & 37.76 & 53.00 & 15.32 & \textemdash{} & \textemdash{} & 17.88 \\
17 & VeBrain\newline{\fontsize{6.5}{7.5}\selectfont 2025\enspace\textbar{}\enspace{}Shanghai AI Lab} & 30.66 & 38.16 & 27.84 & 36.19 & 39.56 & 43.00 & 11.34 & \textemdash{} & \textemdash{} & 18.56 \\
18 & wall-oss-fast\newline{\fontsize{6.5}{7.5}\selectfont 2025\enspace\textbar{}\enspace{}X square robot} & 22.95 & 31.54 & 30.16 & 24.82 & 30.12 & 12.96 & 8.10 & \textemdash{} & \textemdash{} & \textemdash{} \\
19 & Magma\newline{\fontsize{6.5}{7.5}\selectfont 2025\enspace\textbar{}\enspace{}Microsoft} & 19.79 & 31.64 & 32.67 & 17.12 & 25.37 & 14.25 & 10.89 & \textemdash{} & \textemdash{} & 6.57 \\
20 & SpatialVLM\newline{\fontsize{6.5}{7.5}\selectfont 2024\enspace\textbar{}\enspace{}Google DeepMind} & 14.47 & 32.41 & 32.85 & 0.07 & 25.82 & 1.75 & 6.73 & \textemdash{} & \textemdash{} & 1.66 \\
\bottomrule
\end{tabularx}%
}
\end{minipage}\par\medskip

\FloatBarrier
\end{document}